\documentclass[10pt,twocolumn,letterpaper]{article}
\usepackage[pagenumbers]{cvpr}
\usepackage{microtype}
\usepackage{booktabs}
\usepackage{placeins}
\usepackage{multirow}
\usepackage{tikz}
\newcommand{\promptbox}[2]{\par\smallskip\noindent\begin{tikzpicture}
\node[draw=cvprblue!75!black,fill=cvprblue!4,rounded corners=1.5mm,line width=0.6pt,inner xsep=5pt,inner ysep=5pt,text width=\linewidth-10pt-1.2pt,align=left,font=\small] (body) {\rule{0pt}{1.5em}\par #2};
\node[fill=cvprblue!75!black,rounded corners=1.5mm,inner xsep=5pt,inner ysep=3pt,text width=\linewidth-10pt-1.2pt,align=left,font=\small\bfseries,text=white,anchor=north west] at (body.north west) {#1};
\end{tikzpicture}\par\smallskip}
\usepackage{array}
\usepackage{graphicx}
\usepackage{amsmath}
\usepackage{xcolor}
\usepackage{colortbl}
\definecolor{tabhi}{HTML}{8F98C9}
\definecolor{cvprblue}{rgb}{0.21,0.49,0.74}
\usepackage[breaklinks,colorlinks,allcolors=cvprblue]{hyperref}
\hypersetup{
  pdftitle={Looked Up, Not Reconstructed: Vision--Language Models Retrieve Each Box Coordinate at Its Own Decoding Steps},
  pdfauthor={Bo Zeng, Chris Biemann, Xintong Wang}
}

\title{Looked Up, Not Reconstructed:\\Vision--Language Models Retrieve Each Box Coordinate\\at Its Own Decoding Steps}
\author{Bo Zeng$^{1}$\quad Chris Biemann$^{2}$\quad Xintong Wang$^{1,2,*}$\\[4pt]
$^{1}$Alibaba Group\quad $^{2}$Universit\"at Hamburg\\[2pt]
{\footnotesize $^{*}$Corresponding author}}

\begin{document}
\maketitle

\begin{abstract}
Vision--language models (VLMs) write a bounding box as plain text, yet how each coordinate is produced remains unclear. Existing work assumes that the box is determined before writing and that coordinates come from an image grid reconstructed from the model's position ids. Intervening only during one coordinate's decoding steps, across fifteen models from four families, we find that neither holds. First, each coordinate is determined as it is written: moving its edge in the pixels shifts the coordinate when shown during those steps, not before, overriding a coarse earlier draft; the precise edge is read while it is written. Second, coordinates are read from the vision encoder, not reconstructed by the language model: with pixels fixed, shifting the vision encoder's positional encoding moves the coordinate as predicted, whereas shifting the language model's position ids leaves it unchanged. While writing a coordinate, attention keys find the edge token by its visual features and values read its position. Pre-decoding attention therefore finds the object but misses its edges, and many wrong edges arise when attention lands on the wrong token; whether a coordinate is accurate thus hinges on this search. Comparing where attention lands with the written coordinate flags failed boxes without the ground-truth box at test time (+0.09--0.12 AUROC over digit confidence), and re-encoding the 30\% most suspicious boxes on a finer grid recovers 42--50\% of the full Acc@0.9 gain.
\end{abstract}

\begin{figure*}[t]
\centering
\includegraphics[width=\textwidth]{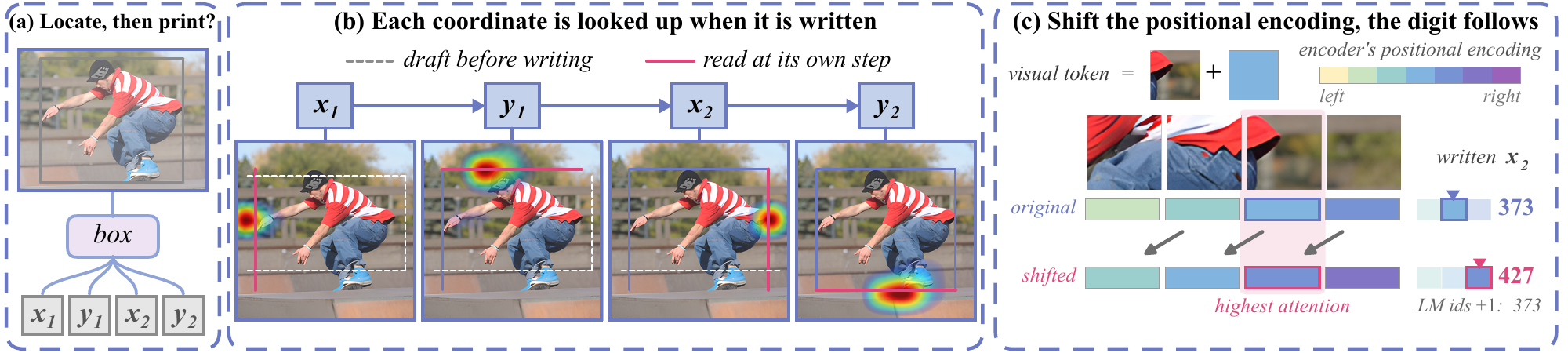}
\caption{\textbf{A VLM looks up each box coordinate as it writes it.} Qwen3-VL-8B, ``skater on the left''. (a) Common view: the box is formed, then printed. (b) Our finding: before writing, the model holds a draft (dashes); each coordinate is read where attention lands on its edge (heat). (c) What is read: the vision encoder's positional encoding of the visual token at the edge. Shifting it by one token, pixels unchanged, moves $x_2$ from 373 to 427; shifting the language model's position ids does not.}
\label{fig:teaser}
\end{figure*}

\section{Introduction}
\label{sec:intro}

Vision--language models (VLMs) turn object localization into next-token prediction: given an image and a phrase such as ``second elephant from the left'', they write the box $[x_1, y_1, x_2, y_2]$ as ordinary text, one coordinate after another~\cite{qwen2025,internvl35}. Each coordinate marks one edge of the object, but little is known about how the model arrives at that number. Existing work rests on two views about \emph{when} and \emph{where} coordinates are determined. On \emph{when}, the whole box is thought to be determined before writing begins. This view underlies work on prompt reading~\cite{prefillgui2026}, pre-decoding attention~\cite{kang2025localization}, and whole-box refinement~\cite{lfpr2026}. On \emph{where}, coordinate values are thought to come from a spatial layout that the language model reconstructs from its own position ids~\cite{schaumloffel2026}.

Prior studies offer three kinds of evidence for these views. Attention before decoding already falls on the referred object~\cite{kang2025localization,prefillgui2026}, and linear probes decode visual-token positions inside the language model~\cite{schaumloffel2026}. Ablating retrieval heads~\cite{vrh2026} or disrupting positional encodings~\cite{tao2026vpsg} over the whole forward pass hurts accuracy. This evidence shows that the model finds the object before writing, and that the language model holds position information. But each study either observes the model before decoding or intervenes across the full pass. Neither kind can therefore tell when each edge is read, or which position signal sets the coordinate.

Answering these two questions requires interventions confined to the decoding steps of one coordinate (\cref{fig:teaser}), changing one position signal at a time (\cref{tab:ops}). Under such interventions, the two views make opposite predictions, so the outcome decides between them. On \emph{when}, we move the object edge that one coordinate marks, either only during its decoding steps, or only before them, restoring it while the coordinate is written. If the box were determined before writing, the coordinate would follow the earlier move. If it were read while written, it would follow only the move during its steps. On \emph{where}, we keep all pixels fixed and shift either the language model's position ids or the position the vision encoder gives each image patch. The coordinate's value comes from whichever signal it follows.

We apply the interventions to fifteen models from four families (Qwen3-VL, InternVL3.5, Gemma-4, and Kimi-VL; 2B--38B), and both answers contradict the two views. On \emph{when}, a coordinate follows only the edge seen during the few decoding steps that write its digits, so it is determined as it is written. This is consistent with the model finding the object before writing. Hiding the image during those steps still yields a rough number, but with a much larger error. Thus, the model holds a coarse draft before writing: it knows where the object is, but not where its edge lies. The precise edge is read during writing and overrides the draft.

On \emph{where}, the coordinate follows the position the vision encoder gives each image patch (visual token), not the language model's position ids. The language model holds position information, but does not take coordinates from it. This answer raises a third question: \emph{how} is the coordinate read? The vision encoder gives every token a position, but it does not know which edge of which object is wanted. Selecting the token at that edge falls to the language model as it writes the coordinate. In attention, keys decide which token is attended, and values decide what is taken from it. We therefore take the image with the moved edge and swap in only its keys or only its values. With moved keys, attention follows the moved edge. With moved values, attention stays in place, yet the coordinate still moves. Keys thus find the edge token by its visual features, and values supply its position. Where attention lands largely decides the written number, and the pixels within the token refine it.

Each answer predicts a kind of failure, and both predictions hold. From \emph{when}, a box read from attention before decoding~\cite{kang2025localization} finds the object but misses its edges. From \emph{how}, because attention decides the number, a wrong-token edge arises when attention lands on the wrong token. Since this attention is visible during generation, we compare where it lands with the written coordinate; a large gap signals a failed search. This gap scores each box without needing its ground-truth box, and flags failed ones. Re-encoding every box on a finer visual grid is costly, and in our tests its gain comes mainly from wrong-token edges. The score can therefore select which boxes to re-encode. Our contributions are:
\begin{enumerate}
\item \textbf{We show that each coordinate is determined as it is written, not before.} Across fifteen models, a coordinate follows a median 93\% of an edge moved only during its decoding steps. If the edge is moved only before them and restored during them, it follows just 1\%. Before writing, the model holds only a much coarser draft. Boxes read from attention before decoding therefore find the object but miss its edges by 8--17$\times$ the written box's error.
\item \textbf{We find that coordinates are looked up from visual tokens, not reconstructed by the language model.} With pixels fixed, shifting the vision encoder's positional encoding moves the coordinate as predicted (median slope 0.93). Shifting the language model's position ids leaves it in place (all slopes within $\pm0.04$). Swapping only keys or only values shows that keys find the edge token by its visual features, and values supply its position. The language model performs the search; the vision encoder supplies the coordinate system.
\item \textbf{We further show that decoding-step attention can check the box.} Wrong-token edges arise when this attention lands on the wrong token. A score that compares where it lands with the written coordinate needs no training and, at test time, no ground-truth box. In our experiments on RefCOCO, it flags failed boxes better than digit confidence (+0.09--0.12 AUROC). Re-encoding only the 30\% most suspicious boxes on a finer grid recovers 42--50\% of the full Acc@0.9 gain.
\end{enumerate}

\section{Related work}
\label{sec:related}

\paragraph{Boxes as text.}
Early sequence-based detectors generate a box as a sequence of tokens~\cite{pix2seq2022,yang2022unitab}, and models such as Florence-2 add dedicated location tokens~\cite{xiao2024florence2}. General-purpose VLMs~\cite{qwen2025,internvl35} instead write coordinates as ordinary digits. This raises the question of whether the model determines the whole box at once or each coordinate separately. Methods that improve these boxes differ in this respect. Parallel decoding~\cite{wang2026locateanything}, inference-time refinement~\cite{lfpr2026}, and overlap rewards~\cite{vlmr12025} handle the box as one unit, whereas token-level methods~\cite{hitoken2026,locus2026} act on individual coordinate tokens. Rather than modifying decoding or training, we ask which unit an unmodified model determines on its own. Once that unit is known, two questions remain: when a coordinate is determined, and where its value comes from.

\paragraph{When coordinates are determined.}
For the first question, some work holds that the box is determined before it is written. In GUI (graphical user interface) grounding, one study finds that first-step attention separates correct from wrong answers, and takes this to show that the target is fixed while the prompt is read~\cite{prefillgui2026}. Another builds a method on the same premise: attention at the last input position already falls on the object and can be converted into a box~\cite{kang2025localization}. Visual question answering shows a similar pattern, where models attend to the correct region even when they answer wrongly~\cite{knowwhere2025}. This evidence shows that the model finds the object before answering, but all of it is observed before decoding, so it does not show that each coordinate is already fixed. Testing when an edge is determined requires moving it either before a coordinate's decoding steps or during them, and seeing which move the coordinate follows.

\paragraph{Where coordinate values come from.}
Writing a number also requires a source of position, and the language model receives two: the vision encoder's positional encoding inside each visual token, and its own position ids over the token sequence. Linear probes find visual-token position more decodable inside the language model than at the projector. One study takes this to show that the language model reconstructs the image layout~\cite{schaumloffel2026}. Such evidence shows that a signal is present or needed, not which one the coordinate follows; shifting each with pixels fixed shows that it follows the vision encoder's encoding (\cref{sec:what}). Removing either signal hurts: shuffling the vision encoder's positional encoding collapses predicted points onto fixed locations~\cite{tao2026vpsg}, and misaligned position ids under token pruning degrade grounding~\cite{gap2025}. 

\paragraph{How decoding steps read the image.}
Reading the value out then takes two steps: the model must find the visual token at the edge, and then take its position. Retrieval heads in language models copy tokens from context~\cite{wu2024retrievalhead}, with an active set that changes from step to step~\cite{dynamicretrieval2026} during both prompt processing and decoding~\cite{mmretrieval2026}. In VLMs, retrieval heads locate and extract visual information~\cite{vrh2026}. For taking, causal tracing~\cite{palit2023} and pathway analysis~\cite{pathways2026} locate the layers where visual information is used, dimension-level patching has been applied to coordinate emission~\cite{juanico2026}, and token-level analyses trace the visual evidence behind semantic outputs~\cite{otat2026,revisit2025}. In text, numbers are represented as linear magnitudes~\cite{zhu2025numbers} or base-10 digit codes~\cite{levy2025base10}. We separate the two by swapping the visual keys and values.

\begin{table}[t]
\centering\footnotesize
\setlength{\tabcolsep}{3pt}
\begin{tabular*}{\columnwidth}{@{\extracolsep{\fill}}l>{\raggedright\arraybackslash}p{0.62\columnwidth}@{}}
\toprule
Intervention & What is used during $\mathcal{T}_E$ \\
\midrule
\multicolumn{2}{@{}l}{\emph{When is $E$ determined?} (\cref{sec:results})} \\
Edge moved & $\tilde K,\tilde V$ of the image with $E$'s edge moved by 15\% of the object's size \\
Moved before & run on the moved image; the original $K,V$ restored during $\mathcal{T}_E$ \\
Image hidden & attention to all visual tokens blocked; $E$ is then the \emph{draft} \\
\multicolumn{2}{@{}l}{\emph{Where does its value come from?} (\cref{sec:what})} \\
Vision shift & original $K$; $\tilde V$ of the image re-encoded with each token given the positional encoding of its neighbor $s$ tokens along $E$'s axis \\
LM shift & $\tilde K,\tilde V$ recomputed with each visual token's position id moved by $s$ tokens along $E$'s axis \\
\multicolumn{2}{@{}l}{\emph{How is it read?} (\cref{sec:how})} \\
Keys / values & $\tilde K$ (or $\tilde V$) of the moved-edge image, the other original \\
\multicolumn{2}{@{}l}{\emph{What causes errors?} (\cref{sec:implications})} \\
Redirected & original $K,V$; the softmax weights on visual tokens shifted by $s$ tokens along $E$'s axis \\
\bottomrule
\end{tabular*}
\caption{\textbf{The interventions.} All but \emph{Moved before} change only what is read from the image during $\mathcal{T}_E$ (\cref{eq:attn}); details in App.~\cref{sec:appendix_impl}.}
\label{tab:ops}
\end{table}

\section{Method}
\label{sec:method}

\paragraph{Setting.}
A model receives an image and a referring expression and writes the box as four integers on a 0--1000 scale in its native order, one coordinate $E\in\{x_1,y_1,x_2,y_2\}$ at a time, with greedy decoding. The language model sees the image as a grid of \emph{visual tokens}, one per merged image patch, and each visual token carries two kinds of position: the vision encoder's \emph{positional encoding}, which marks where its patch lies, and the language model's \emph{position ids}, which place it in the language model's own sequence. Both are input-side tensors, so the pixels can stay fixed while either one is shifted. We test whether $E$ is determined before it is written (\emph{formed in advance}) or retrieved from the image while it is written (\emph{read when written}), and, if the latter, which of the two positions sets its value.

\paragraph{Intervening only while one coordinate is written.}
Interventions replace only what is read from the image, and only within one coordinate's window. Let $\mathcal{T}_E$ be the decoding steps of $E$: from the step that reads the separator before $E$ to the step that emits the separator after it. The first coordinate has no separator before it, so its window starts at the step that emits its first digit; \cref{sec:results} also extends it back over the format prefix.
At each decoding step $t$, every attention head of the language model computes
\begin{equation}
o_t=\operatorname{softmax}\Big(\tfrac{1}{\sqrt{d}}\,q_t\,[K_\text{txt};\,K_\text{vis}]^{\top}\Big)\,[V_\text{txt};\,V_\text{vis}],
\label{eq:attn}
\end{equation}
where $q_t$ is the query of step $t$, $d$ the head dimension, $o_t$ the head output, $K_\text{vis},V_\text{vis}$ the keys and values of the visual tokens, and $K_\text{txt},V_\text{txt}$ those of the text. Unless noted otherwise, an intervention replaces $(K_\text{vis},V_\text{vis})$ with $(\tilde K_\text{vis},\tilde V_\text{vis})$ from an edited input across all layers, solely for $t\in\mathcal{T}_E$. Everything written before $\mathcal{T}_E$, along with the text keys and values, stays as in the unperturbed run. The digits of $E$ are then decoded greedily, so any change in $E$ can come only from what is read from the image during $\mathcal{T}_E$, and the edited image differs from the original only in the edge that $E$ marks, moved by 15\% of the object's size (\cref{sec:results}). \Cref{tab:ops} lists the interventions and the question each answers; \cref{sec:results,sec:what,sec:how,sec:implications} take them in turn.

\begin{table}[t]
\centering\footnotesize
\setlength{\tabcolsep}{1.6pt}
\begin{tabular*}{\columnwidth}{@{\extracolsep{\fill}}lcccccc@{}}
\toprule
 & \multicolumn{4}{c}{When: edge moved} & \multicolumn{2}{c}{Where: shifted, $x_2$} \\
\cmidrule(lr){2-5}\cmidrule(l){6-7}
 & \multicolumn{2}{c}{later three} & \multicolumn{2}{c}{first} & & \\
 & during & before & digits & +pref. & vision & LM \\
\textit{Formed in advance} & \textit{0} & \textit{1} & \textit{0} & \textit{0} & & \\
\textit{Read when written} & \textit{1} & \textit{0} & -- & \textit{1} & & \\
\textit{From LM layout} & & & & & \textit{0} & \textit{1} \\
\textit{From vision encoder} & & & & & \textit{1} & \textit{0} \\
\midrule
Qwen3-VL-4B & \cellcolor{tabhi!42}.94 & .03 & \cellcolor{tabhi!29}.64 & \cellcolor{tabhi!42}.92 & \cellcolor{tabhi!45}1.12 & .00 \\
Qwen3-VL-8B & \cellcolor{tabhi!42}.94 & .02 & \cellcolor{tabhi!34}.76 & \cellcolor{tabhi!40}.88 & \cellcolor{tabhi!41}.91 & .00 \\
Qwen3-VL-30B$^*$ & \cellcolor{tabhi!41}.92 & .01 & \cellcolor{tabhi!39}.86 & \cellcolor{tabhi!41}.91 & \cellcolor{tabhi!45}1.14 & .00 \\
Qwen3-VL-32B & \cellcolor{tabhi!42}.93 & .02 & \cellcolor{tabhi!36}.81 & \cellcolor{tabhi!40}.89 & \cellcolor{tabhi!18}.39 & .00 \\
\midrule
InternVL3.5-2B & \cellcolor{tabhi!41}.91 & .00 & \cellcolor{tabhi!39}.87 & \cellcolor{tabhi!39}.86 & \cellcolor{tabhi!42}.94 & $-$.03 \\
InternVL3.5-4B & \cellcolor{tabhi!42}.94 & .00 & \cellcolor{tabhi!27}.61 & \cellcolor{tabhi!37}.83 & \cellcolor{tabhi!43}.95 & .00 \\
InternVL3.5-8B & \cellcolor{tabhi!43}.96 & .00 & \cellcolor{tabhi!27}.60 & \cellcolor{tabhi!39}.87 & \cellcolor{tabhi!41}.91 & .00 \\
InternVL3.5-14B & \cellcolor{tabhi!42}.94 & .00 & \cellcolor{tabhi!26}.58 & \cellcolor{tabhi!37}.82 & \cellcolor{tabhi!38}.84 & .00 \\
InternVL3.5-30B$^*$ & \cellcolor{tabhi!42}.93 & .01 & \cellcolor{tabhi!35}.78 & \cellcolor{tabhi!40}.88 & \cellcolor{tabhi!42}.93 & .00 \\
InternVL3.5-38B & \cellcolor{tabhi!41}.91 & .01 & \cellcolor{tabhi!29}.64 & \cellcolor{tabhi!40}.88 & \cellcolor{tabhi!30}.65 & .00 \\
\midrule
Gemma-4-E2B & \cellcolor{tabhi!39}.87 & .00 & \cellcolor{tabhi!37}.82 & \cellcolor{tabhi!37}.82 & \cellcolor{tabhi!28}.63 & .02 \\
Gemma-4-12B & \cellcolor{tabhi!41}.91 & .01 & \cellcolor{tabhi!29}.63 & \cellcolor{tabhi!38}.84 & \cellcolor{tabhi!36}.80 & .00 \\
Gemma-4-26B$^*$ & \cellcolor{tabhi!41}.91 & .01 & \cellcolor{tabhi!15}.33 & \cellcolor{tabhi!38}.85 & \cellcolor{tabhi!42}.94 & $-$.01 \\
Gemma-4-31B & \cellcolor{tabhi!41}.91 & .01 & \cellcolor{tabhi!22}.48 & \cellcolor{tabhi!36}.79 & \cellcolor{tabhi!42}.93 & $-$.01 \\
\midrule
Kimi-VL-A3B$^*$ & \cellcolor{tabhi!42}.93 & .01 & \cellcolor{tabhi!39}.88 & \cellcolor{tabhi!39}.87 & \cellcolor{tabhi!45}.99 & .00 \\
\midrule
\textbf{Median} & \textbf{.93} & \textbf{.01} & \textbf{.64} & \textbf{.87} & \textbf{.93} & \textbf{.00} \\
\bottomrule
\end{tabular*}
\caption{\textbf{Each coordinate follows what is read during its own decoding steps $\mathcal{T}_E$.} \emph{When:} share of an edge move followed by the written coordinate when the edge is moved during $\mathcal{T}_E$ or only before it; the first coordinate's window starts at its first digit (digits) or at the format prefix (+pref.). \emph{Where:} slope of $x_2$ against the predicted shift when the vision encoder's positional encoding (vision) or the language model's position ids (LM) are shifted with pixels fixed (1: follows fully; 0: unchanged). Italic rows: what each account predicts (--: no fixed prediction). $^*$Mixture of experts.}
\label{tab:main}
\end{table}

\paragraph{Measures.}
For an edge moved by $\Delta e$, we report the \emph{share followed}, $\Delta E/\Delta e$, where $\Delta E$ is the change in the written coordinate. For a position shift of $s$ tokens on a grid of $n$ tokens along $E$'s axis, which predicts a shift $\Delta\hat E=s\cdot1000/n$, we report the \emph{slope} of $\Delta E$ against $\Delta\hat E$. On both measures, 1 means that $E$ follows the edit fully and 0 that it ignores it. The italic rows of \cref{tab:main} give what each account predicts on each measure; \cref{sec:results,sec:what,sec:how} use these predictions where each test is introduced. Decision rules were fixed before each experiment, and intervals are 95\% bootstrap intervals over images (App.~\cref{sec:appendix_impl}).

\paragraph{Models and data.}
We study fifteen models from four families (Qwen3-VL~\cite{qwen2025}, InternVL3.5~\cite{internvl35}, Gemma-4~\cite{gemma2025}, and Kimi-VL~\cite{kimivl2025}), spanning 2B to 38B parameters (including four mixture-of-experts models), each with its native prompt and box format (Kimi-VL writes fractions, which we multiply by 1000; App.~\cref{tab:models}). All of them ground objects reliably: on RefCOCO, 70--94\% of boxes reach an intersection over union (IoU) of 0.5 (Acc@0.5; Acc@0.9 likewise counts boxes with IoU $\ge 0.9$), and none reproduces annotations verbatim in more than 4\% of cases, so the boxes are not recalled from training data (App.~\cref{tab:behaviour}). Timing and position tests cover all fifteen models; finer analyses use a core group of nine spanning the size range of each family (Qwen3-VL 4B, 8B, 32B; InternVL3.5 2B, 8B, 38B; Gemma-4 E2B, 31B; Kimi-VL-A3B). We evaluate on the 21{,}586 referring expressions of RefCOCO~\cite{yu2016refcoco} (val, testA, testB), with RefCOCOg~\cite{mao2015refcocog} and RefCOCO+ as replications. Because our mechanism questions ask how a correct coordinate is produced for a single referred object, mechanism tests use correctly grounded boxes (IoU $\ge 0.8$); failed boxes are analyzed in \cref{sec:implications}.

\section{When each coordinate is determined}
\label{sec:results}

\begin{figure}[t]
\centering
\includegraphics[width=\linewidth]{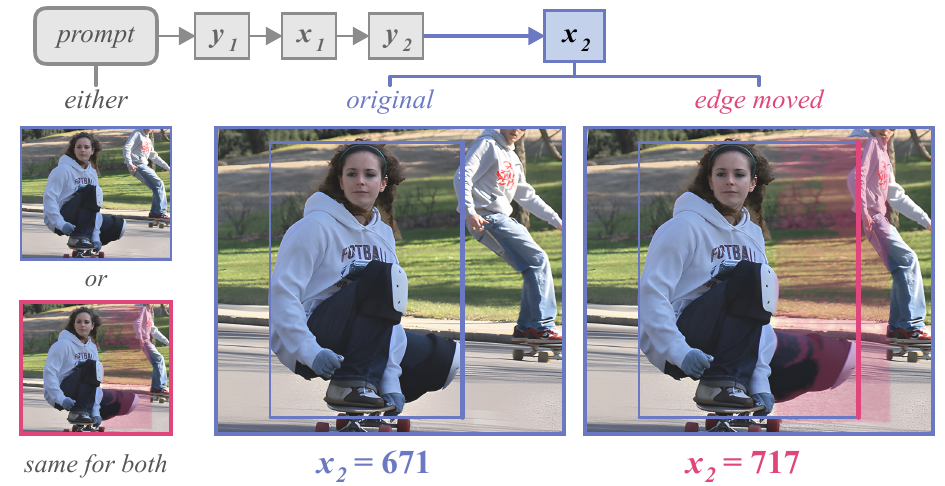}
\caption{\textbf{Only the image seen while a coordinate is written sets it.} Gemma-4-31B writes $x_2=671$; with the right edge moved (pink) only while $x_2$ is written, 717. Moving the edge only before $x_2$ gives 671. Sample closest to the model's median effects.}
\label{fig:when}
\end{figure}

We first examine whether a coordinate is determined before it is written or read from the image during its own decoding steps. A normal run, with one image throughout, cannot separate the two, so we present the model with one image before $\mathcal{T}_E$ and a different one during it, and measure which one $E$ follows. The two images differ only in the edge that $E$ marks, which we move by 15\% of the object's size by resampling a strip of pixels around it; the image size, patch grid, and other three edges are unchanged (\cref{tab:ops}). The moved image is shown either only during $\mathcal{T}_E$ or only before it. Because the model sees the image through the visual keys and values in its KV cache, switching images amounts to replacing these keys and values during $\mathcal{T}_E$; the text keys and values are kept, so whatever the model extracted from the image earlier remains available while $E$ is written. A coordinate formed in advance should follow the image seen before $\mathcal{T}_E$, and one read when written the image seen during it (\cref{tab:main}, italic rows).

\paragraph{Only the image seen during $\mathcal{T}_E$ determines the written coordinate.}
In \cref{fig:when}, Gemma-4-31B writes $x_2=717$ instead of 671 when the right edge is moved while $x_2$ is written, but still 671 when it is moved only before. The same holds for the three coordinates after the first, whose windows start at the separator before them. Across the fifteen models, $E$ follows a median 0.93 of a move made during $\mathcal{T}_E$, but only 0.01 of a move made before (\cref{tab:main}). Three controls show that $E$ responds to the edge itself, not to artifacts of the edit: the same warp on an object-free band barely changes it ($-0.005$ of the move in Qwen3-VL-8B, against 0.91 for the edge), so no generic sensitivity to warping is at work; moving the opposite edge leaves it in place (at most 5\% of the move), so the image's global geometry is not what moves it; and blocking attention to the tokens around its edge, with no pixel edited, still shifts it by 13\% of the object's size, so the change travels through the edge tokens themselves (App.~\cref{tab:gates}). RefCOCOg, RefCOCO+, and GUI screenshots show the same timing (App.~\cref{tab:datasets,sec:appendix_gui}). What sets $E$ is what the model sees while writing it, not before.

\paragraph{Before $\mathcal{T}_E$, the model holds only a coarse draft.}
An earlier estimate might still exist and simply lose out to the reading during $\mathcal{T}_E$. Hiding the image during $\mathcal{T}_E$ exposes it: with attention to all visual tokens blocked, $E$ can rely only on what was extracted before, and we call the number then written the \emph{draft}. The draft lands near the edge but misses it by a median 2.5--16\% of the object's size in Qwen3-VL and 22--43\% in most other models, against 1--3\% for the written coordinate. Nor is it a fixed guess. If the edge is moved before $\mathcal{T}_E$ and the image is then hidden, the draft follows 22--83\% of the move in Qwen3-VL-8B, InternVL3.5-8B, and Gemma-4-31B. With the image visible, the same models follow that earlier move by at most 0.04 (App.~\cref{sec:appendix_gates}). The model thus carries a coarse draft into $\mathcal{T}_E$, and the reading then overrides it.

\paragraph{The first coordinate is likewise read as it is written.}
The first coordinate stands out in \cref{tab:main}: it follows a move during its window by only 0.64. It might rely more on the draft. Its window, however, also opens a step later than the others. Lacking a separator before it, the window starts at the first digit, whereas a later coordinate's window starts at the step that reads the separator. To check whether this step accounts for the gap, we align the windows in both directions. Extended back over the format prefix (\texttt{"bbox\_2d": [} and the like), the first coordinate follows 0.87 of the move; with the separator step dropped, the later three fall to 0.73 (App.~\cref{tab:window}). Most of the gap therefore comes from where the window starts, not from a different mechanism. For every coordinate, part of the reading happens just before the first digit is emitted.

A VLM, then, does not print a box fixed in advance. It enters decoding with only a coarse draft of each edge and reads each coordinate from the image during that coordinate's own decoding steps. Which signal in the image supplies the number it reads is the question of \cref{sec:what}.

\section{Where each coordinate's value comes from}
\label{sec:what}

To write a number, the model must read something that tells where the edge lies, and each visual token carries two such signals: the language model's position id and the vision encoder's positional encoding (\cref{sec:method}). Prior work holds that the language model reconstructs the image layout from its position ids and reads coordinates off that layout~\cite{schaumloffel2026}; alternatively, the coordinate could come straight from the positional encoding of the visual token at the edge.

\begin{figure}[t]
\centering
\includegraphics[width=\linewidth]{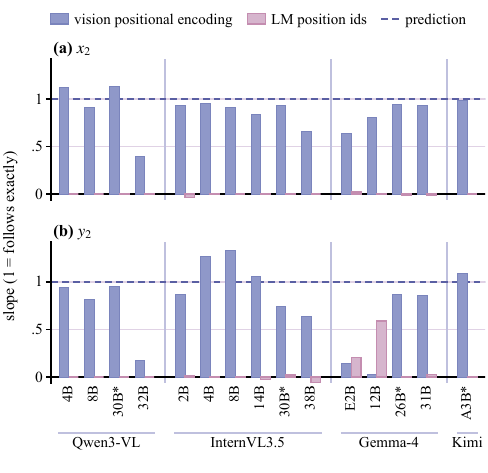}
\caption{\textbf{The coordinate follows the vision encoder's positional encoding, not the language model's position ids.} Slope of the written coordinate ((a) $x_2$, (b) $y_2$) against the prediction (1: follows exactly) when either signal is shifted with pixels fixed, only while that coordinate is written; $^*$Mixture of experts.}
\label{fig:what}
\end{figure}

Moving the edge in the pixels, as in \cref{sec:results}, cannot separate these accounts, because the edge then falls in another token whose position id and positional encoding both differ. Instead, we leave every pixel in place and shift one signal by $s$ tokens along $E$'s axis, again only during $\mathcal{T}_E$ (\cref{tab:ops}). Position ids act on the keys and, through them, on every later layer, so shifting the ids recomputes the visual keys and values. The positional encoding is shifted by re-encoding the image with each token given its neighbor's encoding. Re-encoding would also change the keys and could pull attention elsewhere, so we pair the new values with the original keys; in Qwen3-VL-8B, the attention centroid then moves by at most 0.13 token. On a 0--1000 scale spanning $n$ tokens, a shift of $s$ tokens predicts $\Delta\hat E=s\cdot1000/n$. We report $x_2$ for edges more than one token from the image border ($y_2$ in \cref{fig:what}b; border edges in App.~\cref{sec:appendix_poscode}). A coordinate drawn from one signal should move by this amount when that signal is shifted and stay put when the other is (\cref{tab:main}, italic rows).

\paragraph{Shifting the language model's position ids leaves the coordinate in place.}
None of the fifteen models moves $x_2$ when its position ids are shifted; every slope lies within $\pm0.04$ (\cref{fig:what}, pink). A weak intervention cannot explain this null result. The shift recomputes both keys and values, more than the vision-encoder shift does, and it reaches the output: $x_2$ changes by a few units in many samples, and in the two smallest Gemma-4 models it moves the vertical coordinate (App.~\cref{tab:poscode_all}), so it can move a coordinate that does draw on the ids. Nor does the model recover the layout from the relative order of the ids, which a uniform shift preserves: shuffling all column ids in Qwen3-VL-8B removes that order, yet changes the written coordinate in only 19--22\% of samples, against 80--98\% for shuffled visual keys. So although spatial layout can be decoded from inside the language model~\cite{schaumloffel2026}, the model does not take its horizontal coordinates from that layout. Being decodable is not the same as being used.

\paragraph{Shifting the vision encoder's positional encoding moves the coordinate.}
The vision encoder's signal behaves the opposite way. With pixels and keys untouched, shifting the positional encoding moves $x_2$ by most of the predicted amount in fourteen of the fifteen models, whatever the direction and size of the shift (median slope 0.93; \cref{fig:what}, indigo). Attention stays on the same token, yet the box moves with the position that token now carries, to where the object is not. Qwen3-VL-32B is the one model that follows less (0.39). A uniform shift keeps each token's encoding the same relative to its neighbors; shifting the edge token's encoding alone alters that relation, and Qwen3-VL-32B follows the shift by 0.84--0.91. It thus reads its edge token relative to the surrounding tokens (App.~\cref{sec:appendix_poscode}). RefCOCOg, RefCOCO+, and GUI screenshots give the same picture (App.~\cref{tab:how,sec:appendix_gui}).

The shift that recomputes keys and values thus leaves the coordinate in place, while the one that changes only the values moves it: a coordinate's value is not reconstructed but looked up from the positional encoding of the attended token. Yet every visual token carries such an encoding, so writing the right number also depends on attention finding the token at the edge. \Cref{sec:how} examines how it does so.

\section{How each coordinate is read}
\label{sec:how}

\begin{figure}[t]
\centering
\includegraphics[width=\linewidth]{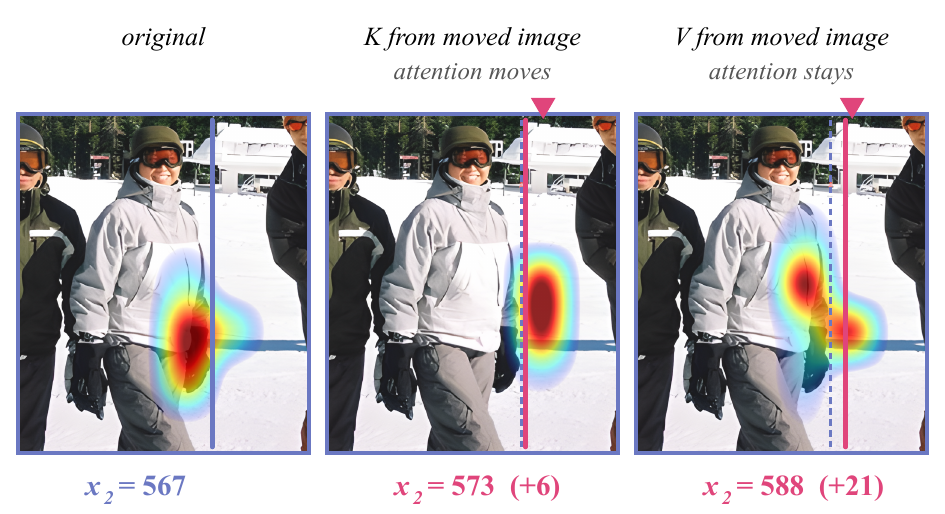}
\caption{\textbf{Keys decide where the step looks; values supply the number.} Qwen3-VL-8B, $x_2$, right edge moved by 30 on the 0--1000 scale, under one visual token (triangle), only while $x_2$ is written. With moved keys, attention (heat) shifts toward the edge but $x_2$ moves $+6$; with moved values, attention stays and $x_2$ moves $+21$. Dashed: original $x_2$; solid: written.}
\label{fig:kv}
\end{figure}
\begin{figure}[t]
\centering
\includegraphics[width=\linewidth]{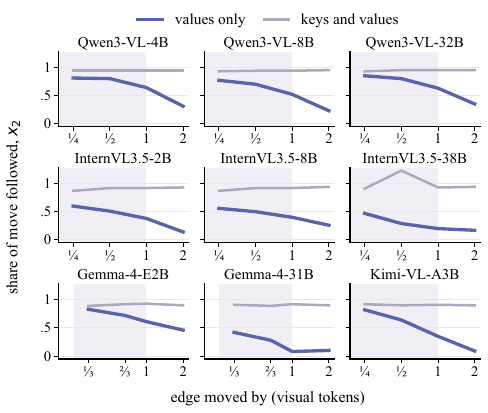}
\caption{\textbf{Values alone carry small moves of the edge; larger moves need the keys.} The edge is moved by a fraction of one visual token (Gemma-4: thirds of its pooled visual token), and only while $x_2$ is written, the moved image's values (V) or keys and values are swapped in. Shaded: moves within one token.}
\label{fig:subdose}
\end{figure}

A decoding step reaches the visual tokens only through attention, in which every token offers a key and a value (\cref{eq:attn}). The keys set how much attention each token receives, and the values set what is returned from the tokens attended. Finding the edge token should therefore fall to the keys, and reading its position to the values. To separate them, the edge must move into another token, so we again move it in the pixels (\cref{sec:results}) but swap in only the moved image's keys, or only its values, during $\mathcal{T}_E$ (\cref{tab:ops}).

\paragraph{Keys find the edge token; values carry its position.}
In all nine core models, attention shifts toward the moved edge when only the keys are swapped, and stays on the original tokens when only the values are (App.~\cref{sec:appendix_how}). The moved image differs from the original in its pixels alone, with every positional encoding unchanged, so the keys can locate the edge only by their visual content---much as retrieval heads select tokens in text~\cite{wu2024retrievalhead}. With the keys alone, attention moves only partway toward the edge (0.22--0.56 of the move), and $E$ moves about as far (App.~\cref{tab:how}). Across samples in Qwen3-VL-8B, the attention centroid predicts the written $x_2$ with slope 0.99: where attention goes, the coordinate follows. One result does not fit this picture, however. Swapping the values alone also moves $E$, by $+21$ in \cref{fig:kv}, although attention has not moved and the attended token's positional encoding is unchanged.

\paragraph{Values also carry where the edge lies near the attended token.}
A token's values are computed from the pixels of its patch, so they may carry where the edge falls within the patch as well as where the patch lies. Such information could carry a small move on its own, whereas a large move takes the edge away from the attended token and would need the keys to find it again. Moving the edge by fractions of a visual token bears this out (\cref{fig:subdose}; all coordinates in App.~\cref{tab:subdose}). Below one token, the values alone carry most of the move; beyond it, their share falls. Swapping keys and values together still follows about 0.9 of the move at every distance, so larger moves are not harder to read; they simply need the keys. The values' share also declines gradually rather than dropping at the token boundary (App.~\cref{sec:appendix_how}). What the values add is therefore a fine position of the edge, not one tied to the token grid. A coordinate is read at two scales: the keys pick a token near the edge, and its values give that token's position, refined by its pixels.

Nor is this keys/values split specific to coordinates. It also appears when the model is asked which word is written in a given box: with a different word pasted into that box, the pasted image's values switch the answer in up to half of the cases, its keys in at most 3\% (App.~\cref{sec:appendix_readtext}). Keys locating tokens by content and values supplying what they hold may thus be a general way in which VLMs read the image while writing.

In short, the language model supplies the search, and the vision encoder the coordinate system, refined by the attended pixels. Both the search and the refinement can fail. A failed search puts attention on the wrong token, and the coordinate then takes that token's position. A successful search can still fall short if the attended pixels show the edge poorly. \Cref{sec:implications} examines both failures and what follows from them.

\section{Implications for readouts, errors, and reliability}
\label{sec:implications}

\begin{figure}[t]
\centering
\includegraphics[width=\linewidth]{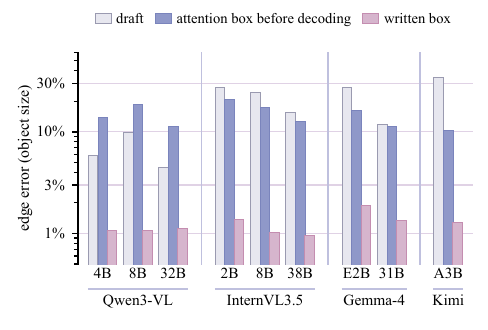}
\caption{\textbf{A box read before decoding finds the object but not its edges.} Median edge error, in units of object size (log scale; later three coordinates), of the draft written with the image hidden during the coordinate's decoding steps, of a box read from attention at the last prompt position, and of the box the model writes.}
\label{fig:predecode}
\end{figure}
\begin{figure}[t]
\centering
\includegraphics[width=\linewidth]{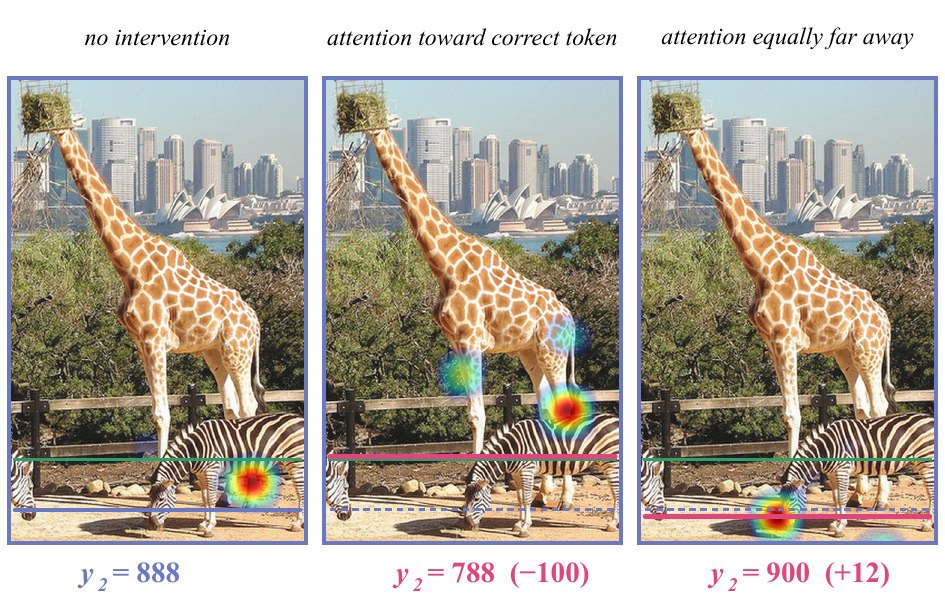}\\[-1pt]{\footnotesize\textbf{(a)}}\\[3pt]
{\footnotesize\setlength{\tabcolsep}{3pt}\begin{tabular*}{\columnwidth}{@{\extracolsep{\fill}}lrccc@{}}
\toprule
 & & \multicolumn{2}{c}{Lands in correct token} & \\
\cmidrule(lr){3-4}
Model & $n$ & toward & away & Difference \\
\midrule
Qwen3-VL-4B & 144 & \cellcolor{tabhi!34}.49 & \cellcolor{tabhi!9}.12 & \cellcolor{tabhi!25}.36\,\tiny[.21,.52] \\
Qwen3-VL-8B & 916 & \cellcolor{tabhi!27}.38 & \cellcolor{tabhi!6}.08 & \cellcolor{tabhi!21}.30\,\tiny[.26,.35] \\
Qwen3-VL-32B & 109 & \cellcolor{tabhi!24}.34 & \cellcolor{tabhi!21}.30 & .04\,\tiny[$-$.12,.19] \\
\midrule
InternVL3.5-2B & 116 & \cellcolor{tabhi!27}.38 & \cellcolor{tabhi!6}.09 & \cellcolor{tabhi!21}.29\,\tiny[.16,.44] \\
InternVL3.5-8B & 99 & \cellcolor{tabhi!44}.63 & \cellcolor{tabhi!5}.07 & \cellcolor{tabhi!39}.56\,\tiny[.42,.69] \\
InternVL3.5-38B & 65 & \cellcolor{tabhi!31}.45 & \cellcolor{tabhi!6}.09 & \cellcolor{tabhi!25}.35\,\tiny[.19,.52] \\
\midrule
Gemma-4-E2B & 204 & \cellcolor{tabhi!27}.39 & \cellcolor{tabhi!5}.08 & \cellcolor{tabhi!22}.31\,\tiny[.20,.41] \\
Gemma-4-31B & 86 & \cellcolor{tabhi!26}.37 & \cellcolor{tabhi!7}.09 & \cellcolor{tabhi!20}.28\,\tiny[.10,.45] \\
\midrule
Kimi-VL-A3B & 169 & \cellcolor{tabhi!19}.28 & \cellcolor{tabhi!10}.14 & \cellcolor{tabhi!10}.14\,\tiny[.03,.25] \\
\bottomrule
\end{tabular*}
}\\[2pt]{\footnotesize\textbf{(b)}}
\caption{\textbf{A misplaced edge follows its decoding-step attention back to the correct visual token.} (a) Qwen3-VL-8B, ``biggest giraffe'': $y_2=888$ lies two tokens below the edge at 794 (green). Shifting its decoding-step attention (heat) toward the edge gives 788; the same shift away gives 900. (b) Wrong-token edges in boxes with IoU $\ge 0.5$: share landing in the correct token after each shift, and the difference (95\% interval over images).}
\label{fig:redirect}
\end{figure}

By \cref{sec:results,sec:what,sec:how}, the model enters decoding with a coarse draft, and during each coordinate's decoding steps the keys search for the edge token while the values return its position. We test what this predicts for readouts before decoding, for errors, and for detecting them.

\paragraph{A box read before decoding finds the object but not its edges.}
Several methods take the box from attention before any coordinate is written~\cite{kang2025localization}. Reading boxes this way from five heads whose last-prompt attention best centers on the object, chosen on a separate split, we find that they land on it in 91--99\% of samples across the nine core models, yet miss its edges by 8--17 times the written box's error (\cref{fig:predecode}). Linear probes hit the same limit: in Qwen3-VL-8B, a probe box from the last prompt position reaches IoU 0.9 in only 10\% of samples, against 80\% for the written box, while at each coordinate's own first decoding step, probes recover that coordinate's value beyond what earlier coordinates predict, in all nine core models (App.~\cref{sec:appendix_probe}). What the state before decoding holds is the object~\cite{kang2025localization,prefillgui2026}; the precise edge enters only as each coordinate is decoded. The same timing bears on early token pruning~\cite{fastv2024}, which is known to hurt grounding~\cite{gap2025,dstp2026}: blocking the tokens around an edge during its decoding steps moves the coordinate (\cref{sec:results}).

\paragraph{Wrong-token edges follow misdirected attention.}
Errors of the written box split about evenly between the two failures named in \cref{sec:how}: in the median model, 17\% of all boxes land on another object or put an edge in the wrong token (a failed search), and another 17\% miss IoU 0.9 with every edge in the correct token (a failed refinement; App.~\cref{fig:closure}). If a wrong-token edge arises because attention went to the wrong token, redirecting that attention should bring the edge back. We shift only the attention weights during $\mathcal{T}_E$ toward the true edge token, leaving the image, keys, and values unchanged (\cref{tab:ops}), and compare with an equal shift away. In eight of the nine core models, the edge returns to the correct token far more often under the shift toward the edge, by 14--56 points (\cref{fig:redirect}). Edges that were already correct move less under the same shift, in seven of the nine models (App.~\cref{sec:appendix_failure}). A misplaced edge is thus an error of where attention went, not of reading the number.

If some search errors arise because the visual grid is coarse, a finer grid should help mainly by fixing wrong-token edges. In five models, re-encoding on a finer grid raises Acc@0.9 by 4.6--6.8 points, and 70--92\% of the gain comes from the 12--16\% of edges that were in the wrong token (App.~\cref{sec:appendix_grid}, which also covers InternVL3.5).

\paragraph{The object, too, is chosen while the coordinates are written.}
Search failures also occur at the scale of whole objects: about half of all boxes below IoU 0.5 land on another object of the same kind (App.~\cref{tab:failure}). Were that object fixed before writing, hiding it only during the coordinates' decoding steps could not change the choice; yet doing so moves 22--27\% of these boxes onto the referred object in Qwen3-VL-8B, -32B, and InternVL3.5-8B, against 2--3\% for equally many random tokens (App.~\cref{sec:appendix_failure}). Even the object is still being chosen while the coordinates are written.

\paragraph{Refinement fails where the attended pixels show the edge poorly.}
Among the misses with every edge already in the correct token (60--73\% of misses at IoU 0.5--0.9), 51--55\% of missed edges fall on thin objects that cover less than a tenth of the edge, roughly twice the rate for accurate edges (23--29\%); some reflect loose annotations (App.~\cref{tab:failure}).

\paragraph{Decoding-step attention flags failed boxes and guides selective re-encoding.}
Redirection needs the true edge, which is unknown at test time; without it, steering or supervising the attention does not improve boxes, since the attention already peaks on the token about to be written (App.~\cref{sec:appendix_quality}). The attention is more useful for telling when a box has failed. We score each box by how far its written coordinates lie from the centroid of their decoding-step attention, and call the result its \emph{suspicion score}; once the heads are chosen on a separate labeled split, the score needs no ground-truth box. On RefCOCO test samples whose annotations were reviewed in Ref-L4~\cite{refl4}, the score flags failed boxes (IoU $< 0.5$) better than digit confidence in all three models tested, by $+.089$ to $+.115$ AUROC (\cref{tab:quality_main}). Boxes it marks most suspicious are more likely to have failed and so stand to gain most from a finer grid. Re-encoding only the 30\% most suspicious recovers 42--50\% of the full Acc@0.9 gain in Qwen3-VL-8B and Gemma-4-31B, against 29--31\% for a random selection of the same size (App.~\cref{tab:selective}).

\begin{table}[t]
\centering\footnotesize
\setlength{\tabcolsep}{3pt}
\begin{tabular*}{\columnwidth}{@{\extracolsep{\fill}}lccc@{}}
\toprule
AUROC & Qwen-8B & InternVL-8B & Gemma-31B \\
\midrule
Decoding-step attention & \cellcolor{tabhi!30}.796 & \cellcolor{tabhi!30}.821 & \cellcolor{tabhi!30}.768 \\
Digit confidence & .690 & .733 & .653 \\
\bottomrule
\end{tabular*}
\caption{\textbf{The decoding steps flag failed boxes without the ground-truth box.} AUROC for boxes below IoU 0.5 on RefCOCO test samples whose annotations were reviewed in Ref-L4~\cite{refl4} (8,790--8,986 per model; Qwen3-VL-8B, InternVL3.5-8B, Gemma-4-31B), heads chosen on a separate labeled split; intervals in App.~\cref{sec:appendix_quality}.}
\label{tab:quality_main}
\end{table}

\section{Conclusion}
\label{sec:conclusion}
By intervening only while one coordinate is written, across fifteen VLMs, we find that each coordinate is determined as it is written: keys find the edge token by its visual features, and values supply its position from the vision encoder, not from the language model's position ids. Boxes read before decoding therefore miss the edges, and wrong-token edges follow attention on the wrong token. Comparing where this attention lands with the written coordinate flags failed boxes without the ground-truth box at test time, and re-encoding the 30\% most suspicious recovers 42--50\% of the full Acc@0.9 gain.

\section*{LLM Usage Statement}
LLM-based assistants were used in this work. They assisted the authors with research discussion, code development, and language editing. The authors verified the code and every reported number and take responsibility for the final content.

{
    \small

}

\clearpage
\appendix
\renewcommand{\topfraction}{.9}\renewcommand{\dbltopfraction}{.9}\renewcommand{\bottomfraction}{.6}\renewcommand{\textfraction}{.07}\renewcommand{\floatpagefraction}{.8}\renewcommand{\dblfloatpagefraction}{.8}\setcounter{topnumber}{3}\setcounter{dbltopnumber}{3}\setcounter{totalnumber}{5}

This appendix supplies the details behind the main text. \Cref{sec:appendix_behaviour} describes the models, prompts, and intervention protocols that all later sections share. \Cref{sec:appendix_gates,sec:appendix_failedboxes,sec:appendix_howsec,sec:appendix_impsec} extend \cref{sec:results,sec:what,sec:how,sec:implications} in turn: when each coordinate is determined, where its value comes from, how it is read, and what follows for readouts, errors, and reliability. \Cref{sec:appendix_gui} applies the same protocol to GUI screenshots, outside natural photography.

\section{Models and setup}
\label{sec:appendix_behaviour}
\label{sec:appendix_impl}
\begin{table}[!htb]
\centering\footnotesize
\setlength{\tabcolsep}{5pt}
\begin{tabular*}{\columnwidth}{@{\extracolsep{\fill}}lccc@{}}
\toprule
Model & Acc@0.5 & Invalid & Gold copy \\
\midrule
\multicolumn{4}{@{}l}{\emph{Studied}} \\
Qwen3-VL-4B & 91.7 & 0.1 & 1.8 \\
Qwen3-VL-8B & 91.8 & 0.0 & 1.9 \\
Qwen3-VL-30B-A3B & 92.2 & 0.0 & 2.2 \\
Qwen3-VL-32B & 93.6 & 0.0 & 1.4 \\
InternVL3.5-2B & 89.0 & 0.0 & 0.7 \\
InternVL3.5-4B & 91.9 & 0.0 & 2.4 \\
InternVL3.5-8B & 92.2 & 0.0 & 2.2 \\
InternVL3.5-14B & 92.8 & 0.1 & 2.7 \\
InternVL3.5-30B-A3B & 93.4 & 0.0 & 4.0 \\
InternVL3.5-38B & 91.7 & 1.4 & 2.8 \\
Gemma-4-E2B & 70.3 & 3.9 & 0.2 \\
Gemma-4-12B & 82.3 & 1.4 & 0.7 \\
Gemma-4-26B-A4B & 78.2 & 7.0 & 0.8 \\
Gemma-4-31B & 84.1 & 3.1 & 0.6 \\
Kimi-VL-A3B & 80.0 & 8.5 & 0.4 \\
\midrule
\multicolumn{4}{@{}l}{\emph{Accuracy reference (behavior only)}} \\
Qwen3.5-2B & 88.3 & 0.4 & 1.6 \\
Qwen3.5-4B & 91.1 & 0.0 & 1.7 \\
Qwen3.5-9B & 92.1 & 0.0 & 1.9 \\
Qwen3.5-27B & 93.7 & 0.1 & 2.3 \\
Qwen3.5-35B-A3B & 93.3 & 0.4 & 2.2 \\
Qwen3.5-397B-A17B & 94.7 & 0.0 & 8.1 \\
Qwen3.6-27B & 93.7 & 0.1 & 2.4 \\
Qwen3.6-35B-A3B & 93.6 & 0.1 & 2.2 \\
Qwen3.8-27B & 92.7 & 0.4 & 2.0 \\
Kimi-K2.6 (API) & 55.4 & 17.8 & 2.1 \\
Kimi-K3 (API) & 83.8 & 8.0 & 2.6 \\
DeepSeek-V4.1-Flash$^\dagger$ & 98.2 & 0.8 & 94.7 \\
\bottomrule
\end{tabular*}
\caption{\textbf{RefCOCO behavior} (\%; $n=21{,}586$ per model, native prompts). Invalid: unparsable outputs; gold copy: outputs identical to the annotation. The lower block, up to 397B, shows how grounding accuracy varies with model size; these models were not used in the interventions; $^\dagger$excluded: it reproduces the annotations verbatim in most samples, likely memorized; we checked every model this way, and the fifteen we study do so in at most 4\%.}
\label{tab:behaviour}
\end{table}

\begin{table}[tbp]
\centering\small
\setlength{\tabcolsep}{3.5pt}
\begin{tabular*}{\columnwidth}{@{\extracolsep{\fill}}lll@{}}
\toprule
Family & Sizes & Vision / LM position \\
\midrule
Qwen3-VL~\cite{qwen2025} & 4B, 8B, 32B, & learned / 2-D \\
 & 30B-A3B$^*$ & \\
InternVL3.5~\cite{internvl35} & 2B, 4B, 8B, 14B, & learned$^\S$ / 1-D \\
 & 38B, 30B-A3B$^*$ & \\
Gemma-4~\cite{gemma2025} & E2B, 12B, 31B, & rotary$^\ddagger$ / 1-D \\
 & 26B-A4B$^*$ & \\
Kimi-VL~\cite{kimivl2025} & A3B$^*$ & learned / 1-D \\
\bottomrule
\end{tabular*}
\caption{\textbf{Models studied.} Vision position: the vision encoder's positional encoding (a learned table added to each patch, or rotary positions inside the encoder); LM position: dimensionality of the language model's rotary position ids for visual tokens. $^*$Mixture-of-experts language model. $^\S$One table per tile and one for a whole-image thumbnail. $^\ddagger$Gemma-4-12B: learned table. Boxes are written as $[x_1,y_1,x_2,y_2]$ on 0--1000 (Qwen3-VL, InternVL3.5), $[y_1,x_1,y_2,x_2]$ on 0--1000 (Gemma-4), or as fractions (Kimi-VL).}
\label{tab:models}
\end{table}

\paragraph{Each model uses its native prompt and box format.}
To ensure that our interventions probe each model's natural generation regime, every model is evaluated using its native grounding prompt and box format (\cref{tab:behaviour,tab:models}), where \emph{expression} denotes the referring expression:

\promptbox{Prompt 1: Qwen3-VL and Kimi-VL}{\emph{Image}\\[2pt]
Locate every object that matches the description ``\emph{expression}'' in the image. Report bbox coordinates in JSON format.}

\promptbox{Prompt 2: InternVL3.5 (native grounding prompt)}{\emph{Image}\\[2pt]
Please provide the bounding box coordinate of the region this sentence describes: \texttt{<ref>}\emph{expression}\texttt{</ref>}}

\promptbox{Prompt 3: Gemma-4}{\emph{Image}\\[2pt]
Find the single object described as ``\emph{expression}'' in the image. Output a JSON list with one entry containing ``box\_2d'' as [ymin, xmin, ymax, xmax] normalized to 0-1000, and ``label''.}

\noindent We adopt Prompt 3 for the Gemma-4 family because evaluating Gemma-4-31B under both JSON prompts shows substantially higher baseline accuracy with Prompt 3 than with Prompt 1 (84.1\% vs.\ 75.5\% at IoU 0.5; \cref{tab:behaviour}).

\paragraph{Decoding is greedy, and each family keeps its native visual grid.}
Baseline accuracy is measured under greedy decoding (temperature 0, up to 512 new tokens), while causal interventions resume greedy decoding from the unperturbed prefix stored immediately before $\mathcal{T}_E$ (up to 64 new tokens). Visual resolution follows each family's standard preprocessing: Qwen3-VL and Kimi-VL preserve native image resolution, producing one visual token per $32\times 32$ and $28\times 28$ pixel patch after spatial merging; InternVL3.5 partitions the image into up to 12 local tiles of $448^2$ pixels accompanied by a global thumbnail (256 visual tokens per tile and thumbnail); and Gemma-4 resizes inputs to a fixed budget of 280 visual tokens.

\paragraph{Interventions replace only the visual keys and values.}
During the target window $\mathcal{T}_E$, we replace only the visual token keys and values $(K_\text{vis}, V_\text{vis})$ across all language-model layers while retaining the unperturbed text keys and values $(K_\text{txt}, V_\text{txt})$ and feeding back earlier tokens unchanged. All runs are executed at batch size one: in bf16 arithmetic, changing the batch size alters the reduction order of floating-point sums, which can occasionally flip a near-tied digit logit even without intervention.

\paragraph{The window $\mathcal{T}_E$ is found from the separators in the generated text.}
Because models emit variable-length prefixes and coordinate strings, $\mathcal{T}_E$ is identified dynamically from the generated text rather than from fixed sequence indices. We count coordinate separators as tokens are written: $\mathcal{T}_E$ spans the steps whose input token brings the separator count to $E$'s position in the box, starting at the step that reads the separator before $E$ and ending at the step that emits the separator after $E$ (which reads $E$'s final digit and closes the number). A subtle tokenization difference distinguishes the first coordinate from the later three in Qwen3-VL, InternVL3.5, and Gemma-4: the opening bracket is a single token (``\texttt{\textvisiblespace[}'' or ``\texttt{[[}''), whereas the inter-coordinate separator comprises two tokens (``\texttt{,}'' followed by a space). Consequently, the first coordinate's digit-only window begins at the step that reads the bracket and emits its first digit, whereas each later coordinate's window includes one preparatory step---the step that reads the comma and emits the space preceding its first digit. For Kimi-VL, which outputs normalized decimals, $\mathcal{T}_E$ includes the leading ``\texttt{0.}'' and the parsed coordinate is multiplied by 1000.

\paragraph{Heads are chosen on held-out images; redirection shifts only their attention weights.}
To localize which attention heads mediate coordinate readout without data leakage, all head selection is performed on a held-out split (\emph{Every data-dependent choice} below). We first determine a model's entry layer---the earliest layer at which patching the moved image's residual stream during $\mathcal{T}_E$ recovers at least 25\% of the all-layer shift---and rank heads within the eight preceding layers by their total visual attention mass at the first-digit step. While the main text reports results for the top 8 heads, all conclusions hold across the top 5, 8, and 20 heads. In the attention redirection experiments (\cref{sec:implications}), we leave the image, keys, and values untouched and shift only the post-softmax visual attention map by $s$ tokens along $E$'s axis during $\mathcal{T}_E$, discarding mass pushed off the grid and rescaling the remaining visual weights to preserve total image attention. This intervention is applied within a single contiguous layer band fixed per model prior to evaluation, defined as the shortest span containing 80\% of the selected edge heads (e.g., layers 20--26 in Qwen3-VL-8B).

\paragraph{Moving one edge leaves the rest of the image in place.}
To move a single object edge $E$ without altering global image geometry or the remaining three edges, we resample a strip spanning the box's orthogonal axis and extending 30\% of the object's size on either side of $E$. Within this strip, pixel columns (or rows) are remapped piecewise linearly so that $E$ shifts by 15\% of the object's size while the strip's outer boundaries remain stationary. Applying the identical warp to an object-free background strip sharing the same rows (available in 2,409 of 8,687 samples in Qwen3-VL-8B) induces a mean shift of only $-0.005$ of the displacement, compared with $0.91$ when warping the object edge itself on the same images. In the converse (\emph{moved-before}) test, the model processes the moved-edge image throughout prefill and all decoding steps prior to $\mathcal{T}_E$, and sees the original image's visual keys and values only during $\mathcal{T}_E$; text keys and values computed from the moved image are preserved so that any coordinate representation cached in text states before $\mathcal{T}_E$ remains intact. Positional-shift experiments circularly shift the vision encoder's positional encoding by 1--4 tokens (two shift magnitudes per direction) or the language model's rotary position ids by 2--4 tokens along $E$'s axis, fitting linear slopes against the parameter-free prediction $\Delta\hat E = s\cdot 1000/n$. Mechanism experiments evaluate accurately grounded boxes (IoU $\ge 0.8$) whose target edge has sufficient margin to shift within the image (4,541--8,687 samples per model for $x_2$), whereas error-mode analyses use the 17,849 RefCOCO test samples whose annotations were manually verified in Ref-L4~\cite{refl4}.

\paragraph{Every data-dependent choice uses images disjoint from the test set.}
Every data-dependent choice---head subsets, probe weights, and fine-tuning hyperparameters---is made on image splits strictly disjoint from the evaluation set. Edge-attending heads are ranked on 30\% of the images and evaluated on the remaining 70\%. Linear probes in Qwen3-VL-8B use ridge regression from the final prompt token's residual stream to the ground-truth coordinate (0--1000), trained on 80\% of images (regularization selected via internal 5-fold cross-validation) and evaluated on the held-out 20\% against mean-prediction and shuffled-label baselines.

\section{When each coordinate is determined}
\label{sec:appendix_gates}

This section extends the timing tests of \cref{sec:results}.

\begin{figure*}[t]
\centering
\includegraphics[width=\textwidth]{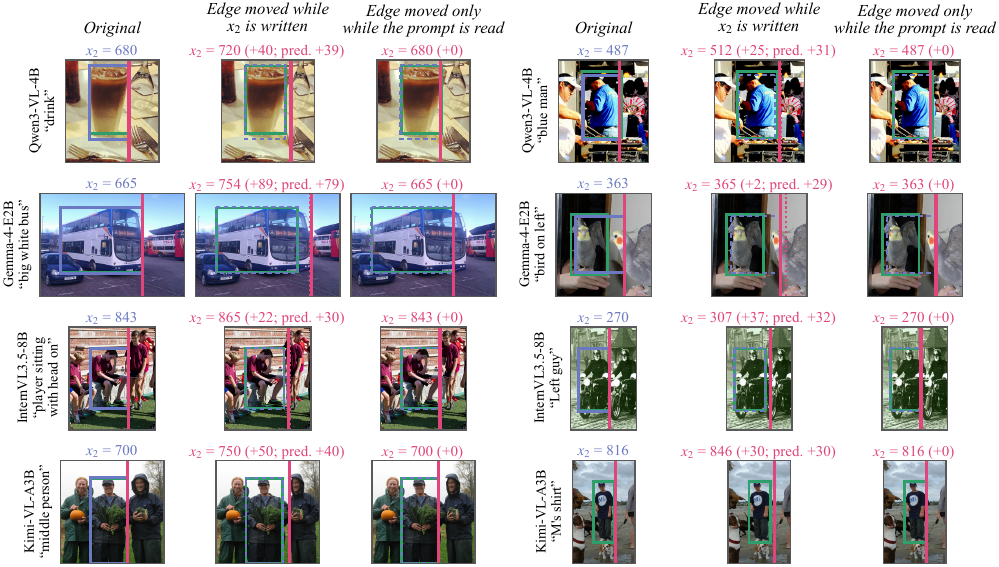}
\caption{\textbf{Timing interventions on unselected random examples across four families} (Qwen3-VL-8B is shown in \cref{fig:ex_ops}). Middle: right edge moved solely while $x_2$ is written; right: edge moved during prompt reading and restored during $x_2$'s decoding steps. Green: ground truth; indigo: unperturbed prediction; pink: perturbed $x_2$; dotted: full-shift prediction. In the second Gemma-4-E2B example (\emph{bird on left}), little of the shift is followed.}
\label{fig:ex_timing}
\end{figure*}

\paragraph{The timing holds for all coordinates, models, and datasets.}
Across all fifteen models, shifting an object edge solely during $\mathcal{T}_E$ moves the written coordinate just as effectively as shifting the edge throughout the entire forward pass (following 0.88--0.96 of the displacement across the later three coordinates), whereas an identical shift applied only before $\mathcal{T}_E$ is ignored (\cref{tab:gates}; unselected examples in \cref{fig:ex_timing}). This sharp temporal boundary is not specific to RefCOCO: replicating the protocol on RefCOCOg and RefCOCO+ (734--4,445 eligible samples per coordinate; \cref{tab:datasets}) yields the same pattern across every model, with pre-$\mathcal{T}_E$ edge moves followed by at most 0.03 on the later three coordinates.

\begin{table}[t]
\centering\footnotesize
\setlength{\tabcolsep}{2pt}
\begin{tabular*}{\columnwidth}{@{\extracolsep{\fill}}lccccc@{}}
\toprule
Model & \begin{tabular}[b]{@{}c@{}}Own edge\\moved\end{tabular} & \begin{tabular}[b]{@{}c@{}}Opposite\\edge\end{tabular} & \begin{tabular}[b]{@{}c@{}}Edge\\blocked\end{tabular} & \begin{tabular}[b]{@{}c@{}}Moved\\before\end{tabular} & \begin{tabular}[b]{@{}c@{}}First\\coord.\end{tabular} \\
\midrule
Qwen3-VL-4B & .92--.96 & .007 & .111 & .046 & .64 \\
Qwen3-VL-8B & .92--.97 & .003 & .121 & .035 & .76 \\
Qwen3-VL-30B-A3B & .91--.95 & .006 & .126 & .024 & .86 \\
Qwen3-VL-32B & .91--.94 & .006 & .084 & .036 & .81 \\
\midrule
InternVL3.5-2B & .86--.96 & .026 & .201 & .013 & .87 \\
InternVL3.5-4B & .90--.97 & .011 & .183 & .008 & .61 \\
InternVL3.5-8B & .95--1.20 & .002 & .180 & .006 & .60 \\
InternVL3.5-14B & .93--.96 & .004 & .191 & .005 & .58 \\
InternVL3.5-30B-A3B & .91--.95 & .004 & .179 & .010 & .78 \\
InternVL3.5-38B & .86--.94 & .002 & .125 & .026 & .64 \\
\midrule
Gemma-4-E2B & .79--.92 & .049 & .183 & .012 & .82 \\
Gemma-4-12B & .90--.93 & .005 & .146 & .007 & .63 \\
Gemma-4-26B-A4B & .88--.92 & .009 & .121 & .015 & .33 \\
Gemma-4-31B & .89--.94 & .003 & .117 & .007 & .48 \\
\midrule
Kimi-VL-A3B & .92--.95 & .011 & .131 & .012 & .88 \\
\bottomrule
\end{tabular*}
\caption{\textbf{Timing interventions across all fifteen models} (three coordinates after the first unless noted). Own edge moved: share of the edge move followed when moved solely during $\mathcal{T}_E$ (range of coordinate means; InternVL3.5-8B $x_2$ mean 1.20 reflects a few extreme outliers, median 0.95). Opposite edge: maximum $|\text{share}|$ when the opposite edge on the same axis is moved. Edge blocked: mean coordinate shift (in object sizes) when attention to the edge's visual tokens is blocked with pixels unchanged. Moved before: maximum share followed when the edge is moved only before $\mathcal{T}_E$. First coord.: own-edge share for the first coordinate under its digit-only window.}
\label{tab:gates}
\end{table}

\begin{table}[!htbp]
\centering\footnotesize
\setlength{\tabcolsep}{3pt}
\begin{tabular*}{\columnwidth}{@{\extracolsep{\fill}}lcccccc@{}}
\toprule
& \multicolumn{3}{c}{RefCOCOg} & \multicolumn{3}{c}{RefCOCO+} \\
\cmidrule(lr){2-4}\cmidrule(l){5-7}
Model & During & Before & First & During & Before & First \\
\midrule
Qwen3-VL-4B & .93 & .03 & .62 & .93 & .03 & .60 \\
Qwen3-VL-8B & .93 & .02 & .81 & .94 & .02 & .81 \\
Qwen3-VL-30B & .94 & .01 & .85 & -- & -- & -- \\
Qwen3-VL-32B & .92 & .02 & .79 & .92 & .02 & .77 \\
InternVL3.5-2B & .93 & .01 & .86 & .91 & .01 & .85 \\
InternVL3.5-4B & .95 & .00 & .60 & -- & -- & -- \\
InternVL3.5-8B & .94 & .00 & .62 & .95 & .01 & .63 \\
InternVL3.5-14B & .94 & .00 & .56 & -- & -- & -- \\
InternVL3.5-30B & .94 & .01 & .78 & -- & -- & -- \\
InternVL3.5-38B & .91 & .01 & .69 & .90 & .01 & .63 \\
Gemma-4-E2B & .92 & .00 & .87 & .91 & $-$.01 & .83 \\
Gemma-4-12B & .91 & .01 & .60 & -- & -- & -- \\
Gemma-4-26B & .91 & .01 & .32 & -- & -- & -- \\
Gemma-4-31B & .93 & .02 & .42 & .92 & .01 & .47 \\
Kimi-VL-A3B & .92 & .01 & .88 & .93 & .01 & .84 \\
\bottomrule
\end{tabular*}
\caption{\textbf{The timing tests on two further datasets.} During, Before: share of the edge move followed when the edge is moved during the coordinate\textquotesingle s decoding steps or only before them, mean over the three coordinates written after the first. First: the first coordinate written, moved during the steps that emit its digits. RefCOCO+ was run on the core group only (--: not run). 30B and 26B: mixture-of-experts models (A3B, A4B).}
\label{tab:datasets}
\end{table}

\paragraph{The draft is coarse, comes from earlier visual access, and is overridden when the image is visible.}
Blocking visual attention during $\mathcal{T}_E$ reveals how much localization the model has completed beforehand. Across architectures, this draft is substantially coarser than the coordinate written with the image visible: hiding the image during $\mathcal{T}_E$ increases median edge error from 0.9--2.9\% of the object's size to 2.5--16\% in the Qwen3-VL family and 22--43\% across most other models (2.4k--8.7k samples per edge). Only two coordinates have a tight draft near 2--3\%, $y_1$ in InternVL3.5-38B and $x_1$ in Gemma-4-31B, whereas the other coordinates of these models miss by 14--23\%. To test whether the draft is an input-independent prior or an estimate formed from earlier visual access, we move the edge before $\mathcal{T}_E$ and then hide the image during $\mathcal{T}_E$. The draft then follows 0.22--0.83 of the earlier move in Qwen3-VL-8B, InternVL3.5-8B, and Gemma-4-31B (8.7k--10.6k samples per model, all 95\% intervals above zero). Patching text hidden states shows that the pre-$\mathcal{T}_E$ draft is carried mainly in the hidden states of earlier coordinate tokens (59--83\% of the draft effect) rather than prompt tokens (22--32\%). Once the image is made visible during $\mathcal{T}_E$, however, this carry-over vanishes ($\le 0.04$), demonstrating that decoding-step lookup actively overrides the earlier draft rather than merely refining it.

\paragraph{Later coordinates are looked up again rather than computed from earlier ones.}
Because the four coordinates are written in sequence, a plausible alternative is that the model looks up only the first corner and computes the opposing corner from a cached object width or height. We test this by teacher-forcing the digits of $x_1$ (or $y_1$) to shift the first edge by 15\% of the object's size while leaving the image unchanged. Rather than shifting in tandem to preserve box dimensions, the later coordinate on the same axis remains anchored to the true visual edge, absorbing at most 0.01--0.03 of the forced shift in $x_2$ (Qwen3-VL-8B and Gemma-4-31B) and 0.00 in $y_2$ (Qwen3-VL-8B). Cross-axis perturbations are similarly negligible (at most $-0.07$ on $y_2$ when forcing $x_1$, confined to roughly 5\% of samples). Each edge is therefore retrieved afresh from the image at its own decoding steps.

\begin{figure}[tbp]
\centering
\includegraphics[width=\linewidth]{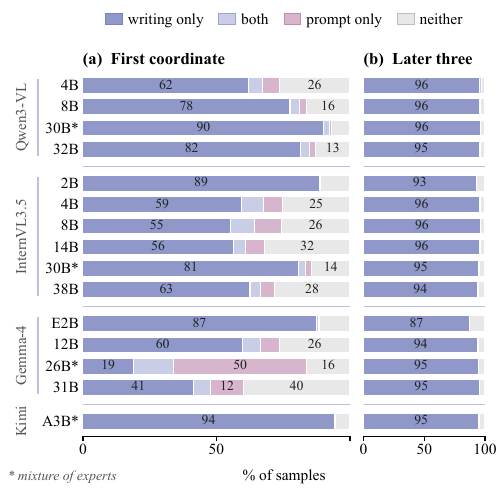}
\caption{\textbf{Sample-level timing breakdown.} Share of samples following an edge moved solely during decoding steps (writing only), solely before them (prompt only), under both, or under neither (threshold: $\ge 50\%$ of the shift): (a) first coordinate under its digit-only window (\cref{tab:window} extends it over the prefix), (b) the three later coordinates.}
\label{fig:firstcoord}
\end{figure}

\paragraph{Aligning the step before the first digit makes the first coordinate behave like the later three.}
When $\mathcal{T}_E$ is restricted strictly to the steps emitting digits, the first coordinate follows a moved edge less completely than the later three (median 0.64 vs.\ 0.93), with up to half of the samples in Gemma-4-26B-A4B following an edge moved prior to the digit steps (\cref{fig:firstcoord}). As noted in \cref{sec:appendix_impl}, however, a later coordinate's window begins one step before its first digit (at the comma separator), whereas a digit-only window for the first coordinate omits any analogous preparatory step. Aligning the window boundaries eliminates this asymmetry (\cref{tab:window}): extending the first coordinate's window backward over the format prefix raises the median share of the move followed from 0.64 to 0.87, while removing the single pre-digit comma step from the later three coordinates drops it from 0.93 to 0.73. In the Gemma-4 family, whose JSON prefix is longer, this preparatory readout distributes across the prefix tokens; in its three larger models (12B, 26B-A4B, and 31B), extending the intervention to also cover post-image prompt tokens accounts for the remaining 0.06--0.14 of the effect, bringing the total share followed to 0.90--0.93 (3.7k--4.1k samples per model; $-0.01$ in Gemma-4-E2B, which already reaches 0.82 within the digit steps).

\begin{table}[tbp]
\centering\footnotesize
\setlength{\tabcolsep}{2.4pt}
\begin{tabular*}{\columnwidth}{@{\extracolsep{\fill}}lcccccc@{}}
\toprule
 & \multicolumn{4}{c}{First coordinate} & \multicolumn{2}{c}{Later three} \\
\cmidrule(lr){2-5}\cmidrule(l){6-7}
 & digits & $+1$ & $+4$ & $+$prefix & full & $-1$ \\
\midrule
Qwen3-VL-4B & .64 & .89 & .92 & .92 & .94 & .64 \\
Qwen3-VL-8B & .76 & .89 & .89 & .88 & .94 & .76 \\
Qwen3-VL-30B-A3B & .86 & .91 & .91 & .91 & .93 & .85 \\
Qwen3-VL-32B & .81 & .89 & .89 & .89 & .92 & .48 \\
\midrule
InternVL3.5-2B & .87 & .87 & .87 & .86 & .91 & .72 \\
InternVL3.5-4B & .61 & .82 & .84 & .83 & .94 & .73 \\
InternVL3.5-8B & .60 & .85 & .87 & .87 & .96 & .81 \\
InternVL3.5-14B & .58 & .78 & .82 & .82 & .94 & .69 \\
InternVL3.5-30B-A3B & .78 & .88 & .88 & .88 & .93 & .60 \\
InternVL3.5-38B & .64 & .85 & .88 & .88 & .91 & .44 \\
\midrule
Gemma-4-E2B & .82 & .82 & .82 & .82 & .89$^\ddagger$ & .88 \\
Gemma-4-12B & .63 & .66 & .84 & .84 & .92 & .67 \\
Gemma-4-26B-A4B & .33 & .54 & .69 & .85 & .91 & .81 \\
Gemma-4-31B & .48 & .67 & .77 & .79 & .91 & .79 \\
\midrule
Kimi-VL-A3B & .88 & .88 & .87 & .87 & .93 & .87 \\
\midrule
\textbf{Median} & \textbf{.64} & \textbf{.85} & \textbf{.87} & \textbf{.87} & \textbf{.93} & \textbf{.73} \\
\bottomrule
\end{tabular*}
\caption{\textbf{Aligning decoding-window boundaries.} Share of the edge move followed across window definitions. First coordinate: digit steps alone, extended back by 1 or 4 tokens, or covering the entire format prefix. Later three (mean): full $\mathcal{T}_E$ starting at the comma step versus omitting that single pre-digit step ($-1$). Means over all eligible samples in this paired run (InternVL3.5-8B $x_2$: median, as in \cref{tab:gates}); full and $-1$ use identical samples, so full can differ from \cref{tab:main} by up to .02 ($^\ddagger$.87 there). Gemma-4 emits $y_1$ before $x_1$.}
\label{tab:window}
\end{table}

\section{Where each coordinate's value comes from}
\label{sec:appendix_failedboxes}\label{sec:appendix_attnshift}\label{sec:appendix_poscode}

This section extends \cref{sec:what}: which positional signal each model's coordinates follow, and why some models follow it less closely than others.

\begin{figure*}[t]
\centering
\includegraphics[width=\textwidth]{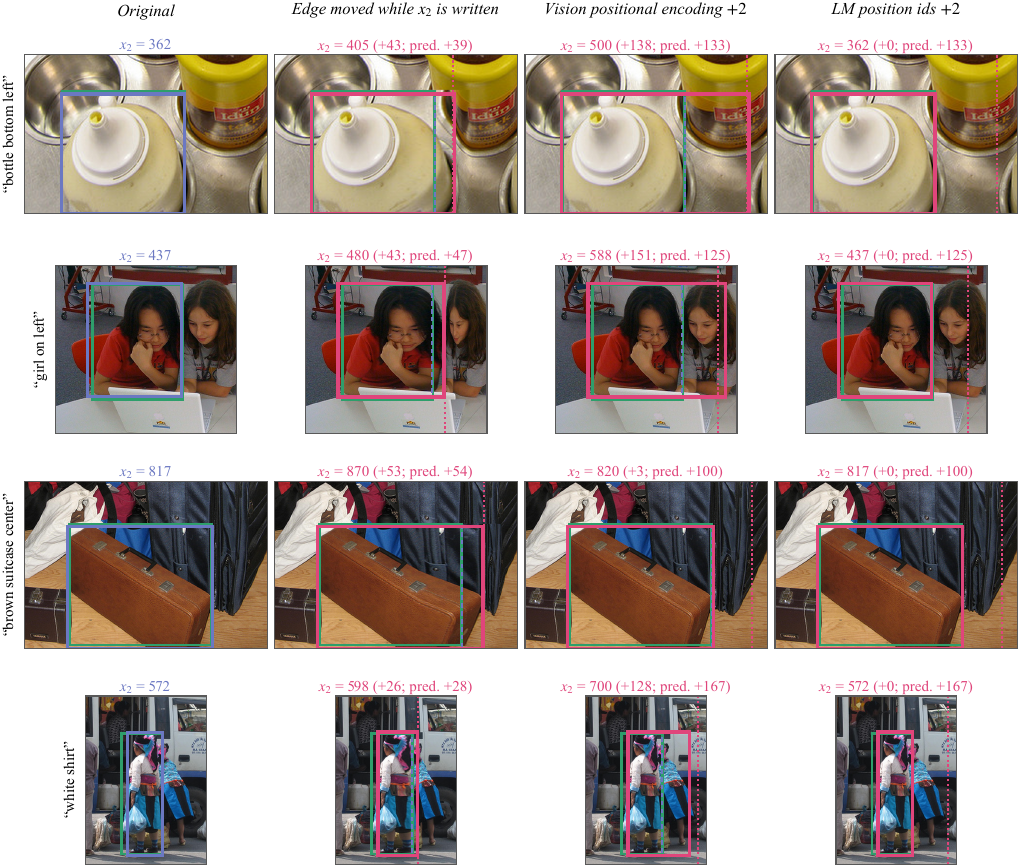}
\caption{\textbf{The three causal manipulations on unselected random examples in Qwen3-VL-8B.} Edge moved: right edge shifted by 15\% of object width solely during $\mathcal{T}_{x_2}$. Vision / LM: vision encoder's positional encoding or language model's position ids shifted by two visual tokens with pixels fixed, solely during $\mathcal{T}_{x_2}$. Subsequent tokens are decoded without intervention (differing from the stored run by at most 7 units on 0--1000). Indigo: unperturbed box (dashed where overlapping); pink: perturbed box; dotted: predicted $x_2$; green: ground truth. In the third row, the vision shift is not followed.}
\label{fig:ex_ops}
\end{figure*}

\paragraph{All fifteen models take horizontal coordinates from the vision encoder, whatever its positional design.}
The four model families encode visual position in different ways (\cref{tab:models}): Qwen3-VL, Kimi-VL, and Gemma-4-12B add a single learned patch table; the other Gemma-4 models apply rotary embeddings inside the vision encoder; and InternVL3.5 keeps separate learned tables for local tiles and the global thumbnail. Despite these differences, all fifteen models rely on the vision encoder's positional signal rather than language-model position ids for horizontal coordinates (\cref{tab:poscode_all}; unselected examples in \cref{fig:ex_ops}). In InternVL3.5, shifting the thumbnail and tile encodings separately reveals an architectural division of labor: horizontal ($x$) coordinates follow the global thumbnail grid, whereas vertical ($y$) coordinates follow the local tile grid. Across all families, we apply circular shifts to the vision encoder's positional encoding and swap in only the resulting visual values $\tilde V_\text{vis}$ alongside the unperturbed keys $K_\text{vis}$, ensuring that attention stays anchored on the same visual tokens (centroid shift $\le 0.13$ token in Qwen3-VL-8B). Shifting the language model's rotary position ids circularly within rows or columns (or fully shuffling column ids in Qwen3-VL-8B) perturbs the computation, altering $x_2$ by a median of 0--9 units in 4--92\% of samples, yet produces near-zero systematic shift in horizontal position across all fifteen models, against 39--208 units under the vision-encoder shift. Only the vertical coordinates of Gemma-4-E2B and -12B draw partly on language-model position ids (\cref{tab:poscode_all}).

\paragraph{Qwen3-VL-32B reads its edge token relative to its neighbors.}
Qwen3-VL-32B follows a shift of the whole positional encoding less than the other models (0.39 for $x_2$; \cref{tab:poscode_all}). To find out why, we shift the encoding of the edge token alone, or of all other tokens alone, by four tokens. On 9,185 held-out samples, shifting the edge token's encoding toward smaller positions is followed by 0.84--0.91 on $y_1$, $x_2$, and $y_2$, whereas shifting all other tokens the same way moves the coordinate in the opposite direction ($-0.14$ to $-0.46$). The model therefore reads the edge token's position relative to its neighbors; shifting the whole table preserves that difference, which is why the whole-table slope is low.

\paragraph{Edges at the image border follow the shift less and are excluded.}
When an object edge lies within a single visual token of the image border, shifting the positional encoding moves the written coordinate less strongly. Among the 33 model--edge pairs whose interior slope is at least 0.5, 28 show a reduced slope within the outermost token ring, dropping to a median 0.58 of their interior slope (with the sharpest attenuation in Qwen3-VL-8B, where the median share followed at the border falls to 0.00--0.35 across $y_1, x_2, y_2$ versus 0.86--0.92 in the interior). Because this weakening is confined to the outermost token ring, all reported positional slopes exclude edges within one token of the border and discard rare out-of-range outputs outside 0--1000 ($\le 0.6\%$ of samples).

\begin{table}[tbp]
\centering\small
\setlength{\tabcolsep}{3pt}
\begin{tabular*}{\columnwidth}{@{\extracolsep{\fill}}lccccc@{}}
\toprule
 & \multicolumn{2}{c}{$x_2$} & \multicolumn{2}{c}{$y_2$} & LM \\
\cmidrule(lr){2-3}\cmidrule(lr){4-5}
Model & vision & LM & vision & LM & changed \\
\midrule
Qwen3-VL-4B & \cellcolor{tabhi!42}1.12 & .000 & \cellcolor{tabhi!35}.946 & .000 & 23\% \\
Qwen3-VL-8B & \cellcolor{tabhi!34}.914 & .000 & \cellcolor{tabhi!30}.813 & .000 & 24\% \\
Qwen3-VL-30B-A3B & \cellcolor{tabhi!42}1.14 & $-$.001 & \cellcolor{tabhi!36}.949 & .000 & 23\% \\
Qwen3-VL-32B & \cellcolor{tabhi!15}.393 & $-$.001 & .176 & .000 & 19\% \\
\midrule
InternVL3.5-2B & \cellcolor{tabhi!35}.935 & $-$.035 & \cellcolor{tabhi!33}.874 & .011 & 74\% \\
InternVL3.5-4B & \cellcolor{tabhi!36}.950 & $-$.001 & \cellcolor{tabhi!45}1.27 & .005 & 34\% \\
InternVL3.5-8B & \cellcolor{tabhi!34}.913 & .000 & \cellcolor{tabhi!45}1.34 & .003 & 24\% \\
InternVL3.5-14B & \cellcolor{tabhi!31}.835 & .001 & \cellcolor{tabhi!40}1.06 & $-$.026 & 21\% \\
InternVL3.5-30B-A3B & \cellcolor{tabhi!35}.929 & $-$.005 & \cellcolor{tabhi!28}.738 & .022 & 34\% \\
InternVL3.5-38B & \cellcolor{tabhi!25}.655 & .000 & \cellcolor{tabhi!24}.642 & $-$.059 & 22\% \\
\midrule
Gemma-4-E2B & \cellcolor{tabhi!24}.634 & .022 & .139 & .206 & 76\% \\
Gemma-4-12B & \cellcolor{tabhi!30}.804 & .004 & .026 & .588 & 46\% \\
Gemma-4-26B-A4B & \cellcolor{tabhi!35}.942 & $-$.012 & \cellcolor{tabhi!33}.869 & $-$.005 & 89\% \\
Gemma-4-31B & \cellcolor{tabhi!35}.930 & $-$.014 & \cellcolor{tabhi!32}.864 & .027 & 92\% \\
\midrule
Kimi-VL-A3B & \cellcolor{tabhi!37}.990 & .000 & \cellcolor{tabhi!41}1.09 & .002 & 4\% \\
\bottomrule
\end{tabular*}
\caption{\textbf{Positional-shift slopes across all fifteen models.} Slope of the written coordinate against the parameter-free prediction when shifting the vision encoder's positional encoding (vision) or the language model's position ids (LM) with pixels fixed. LM changed: percentage of $x_2$ outputs (including border edges) that change by at least one unit under the LM shift (median change 0--9 units), confirming that the intervention perturbs the forward pass without moving the coordinate's spatial value.}
\label{tab:poscode_all}
\end{table}

\paragraph{The lookup holds across datasets, near-miss boxes, and object sizes.}
Both the timing specificity and the vision-encoding slopes hold across RefCOCOg, RefCOCO+ (\cref{tab:how}), near-miss boxes (within $0.10$ in eight of nine core models), and all quartiles of RefCOCO object size; on much smaller COCO medium-scale targets ($32^2$--$96^2$ pixels from Ref-L4), vision slopes moderate in InternVL3.5 and Gemma-4 (to 0.31--0.80).

\section{How each coordinate is read}
\label{sec:appendix_howsec}

This section extends \cref{sec:how}: how keys and values divide the work, and where in the network the readout happens.

\subsection{How keys and values divide the work}
\label{sec:appendix_how}

\paragraph{Keys find the edge token; values carry its position, including sub-token moves.}
Swapping visual keys and values separately during $\mathcal{T}_E$ isolates how the target patch is found and how its coordinate is extracted (\cref{tab:how,tab:subdose}). Across all nine core models, swapping keys alone shifts edge-head attention toward the displaced edge ($0.22$--$0.56$ of the move for $x_2$, versus $-0.14$ to $0.11$ under swapped values), whereas swapping values alone conveys sub-token edge displacements while attention stays fixed on the original token (holding across all nine models for $x_2, y_1$ and seven for $y_2$). For larger displacements (\cref{tab:how}), both components are needed to move the coordinate fully ($0.90$--$0.95$ under joint K+V swaps in \cref{tab:subdose}), though individual models weight partial swaps differently (InternVL3.5-38B follows keys more than values at 0.58 vs.\ 0.18, while Gemma-4-31B requires both keys and values to translate its 0.47 attention shift into a coordinate shift). Crucially, the fall-off of value-only following with distance reflects displacement magnitude rather than discrete patch boundaries: quarter- and half-token shifts that cross into an adjacent visual token are followed just as well via values alone as equal-distance shifts that stay within the same token (median difference $+0.04$ and $+0.03$ for $x_2$ and $y_2$ across 18 model--distance pairs, none significantly lower). When visual positional encodings and local pixel shifts are pitted directly against each other in opposite directions (Qwen3-VL-8B), the positional encoding dominates, pulling the written coordinate against the pixel displacement by 0.45--0.61 of the shift.

\begin{figure*}[t]
\centering
\includegraphics[width=0.56\textwidth]{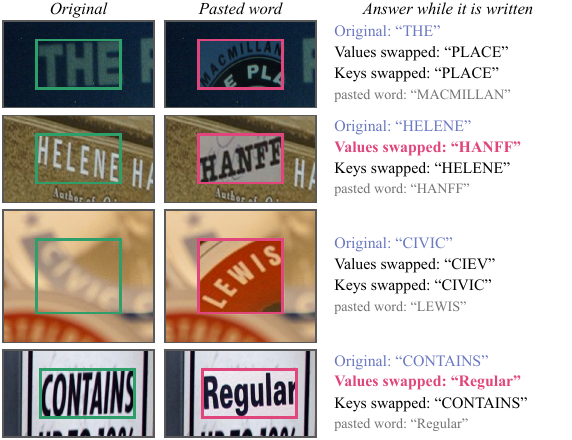}
\caption{\textbf{Scene text reading under key versus value swaps, unselected random examples} (Qwen3-VL-8B on instances where both original and donor words are read accurately without intervention). Visual values or keys from the donor-pasted image are swapped in solely during answer emission. Bold pink: written answer matches the pasted donor word; black: original or other word. In the first row, the pasted crop partially includes an adjacent word (``PLA\ldots''), causing both swaps to emit ``PLACE''; in the third row, the value-swap output blends characters of the original and donor words.}
\label{fig:ex_read}
\end{figure*}

\paragraph{The same split governs reading a word in a box.}\label{sec:appendix_readtext}
To test whether the same split holds beyond coordinates, we ask models to read the word inside a specified bounding box across 8,576 legible horizontal HierText~\cite{long2022hiertext} instances and swap in visual keys or values from an image with a similarly shaped donor word pasted into that box, solely during answer emission (\cref{tab:readtext}; random examples in \cref{fig:ex_read}). Across all eight models capable of baseline word reading, swapping visual values switches the written answer to the pasted donor word in up to 50\% of instances (Qwen3-VL-4B), whereas swapping visual keys almost never does ($\le 2.7\%$). When asked instead for the dominant color in the same box, keys and values contribute roughly equally in six of nine models.

\paragraph{Later digits stay close to the value when the first digit is forced.}
Because coordinates are written digit by digit in base 10, we test whether later digits still depend on the target value once the leading digit is fixed. When the leading (hundreds) digit of a three-digit $x_2$ or $y_2$ coordinate is teacher-forced one unit below (or above) the model's chosen digit, the tens digit saturates to 9 (or 0) in 57--96\% of samples across all eight integer-writing core models (\cref{tab:how}), keeping the written number close to its unperturbed value.

\begin{table*}[t]
\centering\small
\setlength{\tabcolsep}{5pt}
\begin{tabular}{@{}lcccccccc@{}}
\toprule
& \multicolumn{2}{c}{Vision-encoding slope, $x_2$} & \multicolumn{4}{c}{Keys and values, $x_2$} & \multicolumn{2}{c}{Digit saturation} \\
\cmidrule(lr){2-3}\cmidrule(lr){4-7}\cmidrule(l){8-9}
Model & RefCOCOg & RefCOCO+ & Keys only & Values only & Attn.\ (keys) & Small move & Down$\to$9 & Up$\to$0 \\
\midrule
Qwen3-VL-4B & \cellcolor{tabhi!42}1.11 & \cellcolor{tabhi!41}1.10 & \cellcolor{tabhi!15}.41 & \cellcolor{tabhi!24}.65 & \cellcolor{tabhi!18}.49 & \cellcolor{tabhi!29}.78 & .80 & .92 \\
Qwen3-VL-8B & \cellcolor{tabhi!34}.914 & \cellcolor{tabhi!35}.925 & \cellcolor{tabhi!12}.32 & \cellcolor{tabhi!22}.60 & \cellcolor{tabhi!13}.35 & \cellcolor{tabhi!27}.72 & .80 & .94 \\
Qwen3-VL-32B & \cellcolor{tabhi!14}.382 & \cellcolor{tabhi!15}.387 & .29 & \cellcolor{tabhi!24}.65 & \cellcolor{tabhi!21}.56 & \cellcolor{tabhi!30}.80 & .94 & .94 \\
InternVL3.5-2B & \cellcolor{tabhi!35}.945 & \cellcolor{tabhi!35}.931 & \cellcolor{tabhi!12}.33 & \cellcolor{tabhi!14}.38 & \cellcolor{tabhi!12}.33 & \cellcolor{tabhi!18}.48 & .86 & .95 \\
InternVL3.5-8B & \cellcolor{tabhi!35}.921 & \cellcolor{tabhi!34}.911 & \cellcolor{tabhi!13}.34 & \cellcolor{tabhi!18}.48 & \cellcolor{tabhi!13}.35 & \cellcolor{tabhi!22}.60 & .82 & .81 \\
InternVL3.5-38B & \cellcolor{tabhi!24}.634 & \cellcolor{tabhi!24}.643 & \cellcolor{tabhi!22}.58 & .18 & \cellcolor{tabhi!17}.45 & .28 & .80 & .79 \\
Gemma-4-E2B & \cellcolor{tabhi!24}.646 & \cellcolor{tabhi!24}.650 & \cellcolor{tabhi!22}.59 & \cellcolor{tabhi!24}.65 & .30 & \cellcolor{tabhi!28}.74 & .96 & .92 \\
Gemma-4-31B & \cellcolor{tabhi!34}.915 & \cellcolor{tabhi!34}.911 & $-$.10 & \cellcolor{tabhi!13}.35 & \cellcolor{tabhi!18}.47 & \cellcolor{tabhi!17}.46 & .64 & .57 \\
Kimi-VL-A3B & \cellcolor{tabhi!37}.978 & \cellcolor{tabhi!37}.985 & .16 & \cellcolor{tabhi!18}.47 & .22 & \cellcolor{tabhi!29}.77 & n/a & n/a \\
\bottomrule
\end{tabular}
\caption{\textbf{How the coordinate is read across the core group.} Vision-encoding slope: replication on RefCOCOg and RefCOCO+ (RefCOCO in \cref{tab:poscode_all}). Keys and values: share of the edge move followed when swapping only visual keys or only visual values; Attn.\ (keys): shift of edge-head attention centroid under swapped keys; Small move: value-only share pooled over the two sub-token shifts (\cref{tab:subdose} reports the four-distance paired subset). Digit saturation: on three-digit $x_2$ and $y_2$ outputs, fraction of samples in which the second digit saturates to 9 (or 0) when the leading digit is forced one unit below (or above) the unperturbed digit; n/a: Kimi-VL emits fractions.}
\label{tab:how}
\end{table*}

\begin{table*}[t]
\centering\small
\setlength{\tabcolsep}{4pt}
\begin{tabular}{@{}lcccccccc@{}}
\toprule
 & \multicolumn{4}{c}{$x_2$, values only, move of (tokens)} & K+V & \multicolumn{3}{c}{$\Delta$, values only} \\
\cmidrule(lr){2-5}\cmidrule(l){7-9}
Model & $\frac14$ & $\frac12$ & 1 & 2 & 2 & $x_2$ & $y_1$ & $y_2$ \\
\midrule
Qwen3-VL-4B & \cellcolor{tabhi!36}.81 & \cellcolor{tabhi!36}.80 & \cellcolor{tabhi!29}.64 & \cellcolor{tabhi!14}.31 & .94 & \cellcolor{tabhi!22}.49\,\tiny[.44,.54] & \cellcolor{tabhi!31}.70\,\tiny[.65,.75] & \cellcolor{tabhi!16}.35\,\tiny[.31,.39] \\
Qwen3-VL-8B & \cellcolor{tabhi!35}.77 & \cellcolor{tabhi!31}.70 & \cellcolor{tabhi!23}.52 & \cellcolor{tabhi!10}.23 & .95 & \cellcolor{tabhi!23}.51\,\tiny[.46,.55] & \cellcolor{tabhi!26}.58\,\tiny[.53,.63] & \cellcolor{tabhi!19}.42\,\tiny[.36,.49] \\
Qwen3-VL-32B & \cellcolor{tabhi!38}.85 & \cellcolor{tabhi!36}.80 & \cellcolor{tabhi!28}.63 & \cellcolor{tabhi!16}.35 & .95 & \cellcolor{tabhi!21}.47\,\tiny[.43,.51] & \cellcolor{tabhi!27}.60\,\tiny[.53,.67] & \cellcolor{tabhi!18}.39\,\tiny[.34,.45] \\
\midrule
InternVL3.5-2B & \cellcolor{tabhi!27}.60 & \cellcolor{tabhi!23}.51 & \cellcolor{tabhi!17}.38 & \cellcolor{tabhi!6}.14 & .93 & \cellcolor{tabhi!18}.41\,\tiny[.28,.53] & \cellcolor{tabhi!23}.52\,\tiny[.46,.59] & \cellcolor{tabhi!23}.51\,\tiny[.45,.56] \\
InternVL3.5-8B & \cellcolor{tabhi!25}.56 & \cellcolor{tabhi!22}.50 & \cellcolor{tabhi!18}.40 & \cellcolor{tabhi!12}.26 & .94 & \cellcolor{tabhi!12}.27\,\tiny[.19,.36] & \cellcolor{tabhi!16}.35\,\tiny[.31,.38] & \cellcolor{tabhi!10}.23\,\tiny[.18,.27] \\
InternVL3.5-38B & \cellcolor{tabhi!21}.47 & \cellcolor{tabhi!13}.29 & \cellcolor{tabhi!9}.20 & \cellcolor{tabhi!8}.17 & .94 & \cellcolor{tabhi!9}.21\,\tiny[.14,.29] & \cellcolor{tabhi!9}.19\,\tiny[.17,.22] & \cellcolor{tabhi!6}.13\,\tiny[.10,.17] \\
\midrule
Gemma-4-E2B & \cellcolor{tabhi!37}.83$^\dagger$ & \cellcolor{tabhi!32}.72$^\dagger$ & \cellcolor{tabhi!27}.61 & \cellcolor{tabhi!21}.46 & .90 & \cellcolor{tabhi!14}.32\,\tiny[.18,.48] & \cellcolor{tabhi!28}.62\,\tiny[.49,.77] & $-$.12\,\tiny[$-$.33,.07] \\
Gemma-4-31B & \cellcolor{tabhi!19}.42$^\dagger$ & \cellcolor{tabhi!13}.28$^\dagger$ & \cellcolor{tabhi!4}.08 & \cellcolor{tabhi!4}.10 & .90 & \cellcolor{tabhi!12}.26\,\tiny[.07,.43] & \cellcolor{tabhi!13}.28\,\tiny[.23,.34] & .03\,\tiny[$-$.28,.28] \\
\midrule
Kimi-VL-A3B & \cellcolor{tabhi!37}.82 & \cellcolor{tabhi!29}.64 & \cellcolor{tabhi!16}.35 & \cellcolor{tabhi!4}.09 & .90 & \cellcolor{tabhi!29}.64\,\tiny[.53,.75] & \cellcolor{tabhi!37}.82\,\tiny[.68,.96] & \cellcolor{tabhi!18}.39\,\tiny[.28,.51] \\
\bottomrule
\end{tabular}
\caption{\textbf{Values alone carry small moves of the edge.} The edge is moved by a fraction of one visual token (Qwen3-VL, Kimi-VL: $2\times2$ merged patch; InternVL3.5: thumbnail token; Gemma-4: pooled token, $^\dagger$moves of $\frac13$ and $\frac23$ token), and only during its decoding steps the values (V) or keys and values (K+V) of the moved image are swapped in. Entries: share of the move followed. $\Delta$: mean of the two sub-token moves minus the two-token move, values only; 95\% intervals over images.}
\label{tab:subdose}
\end{table*}

\begin{table}[tbp]
\centering\small
\setlength{\tabcolsep}{5pt}
\begin{tabular*}{\columnwidth}{@{\extracolsep{\fill}}lcccc@{}}
\toprule
& \multicolumn{2}{c}{Word} & \multicolumn{2}{c}{Color} \\
\cmidrule(lr){2-3}\cmidrule(l){4-5}
Model & values & keys & values & keys \\
\midrule
Qwen3-VL-4B & \cellcolor{tabhi!22}.50 & .005 & \cellcolor{tabhi!9}.20 & .06 \\
Qwen3-VL-8B & \cellcolor{tabhi!21}.46 & .011 & \cellcolor{tabhi!8}.17 & .07 \\
Qwen3-VL-32B & \cellcolor{tabhi!15}.33 & .005 & \cellcolor{tabhi!5}.11 & .05 \\
InternVL3.5-2B & n/a & n/a & \cellcolor{tabhi!9}.19 & \cellcolor{tabhi!9}.21 \\
InternVL3.5-8B & \cellcolor{tabhi!6}.14 & .021 & .09 & .09 \\
InternVL3.5-38B & .09 & .015 & .05 & .05 \\
Gemma-4-E2B & \cellcolor{tabhi!17}.37 & .027 & \cellcolor{tabhi!15}.33 & \cellcolor{tabhi!14}.30 \\
Gemma-4-31B & .06 & .004 & .04 & .04 \\
Kimi-VL-A3B & \cellcolor{tabhi!17}.37 & .021 & .10 & .09 \\
\bottomrule
\end{tabular*}
\caption{\textbf{Key--value dissociation in scene text and color reading.} Fraction of answers switching to the pasted donor word or color when only visual values or only visual keys are swapped in during answer emission. n/a: InternVL3.5-2B reads too few words correctly without intervention to be tested.}
\label{tab:readtext}
\end{table}

\subsection{Where in the network the readout happens}

\begin{figure}[tbp]
\centering
\includegraphics[width=\linewidth]{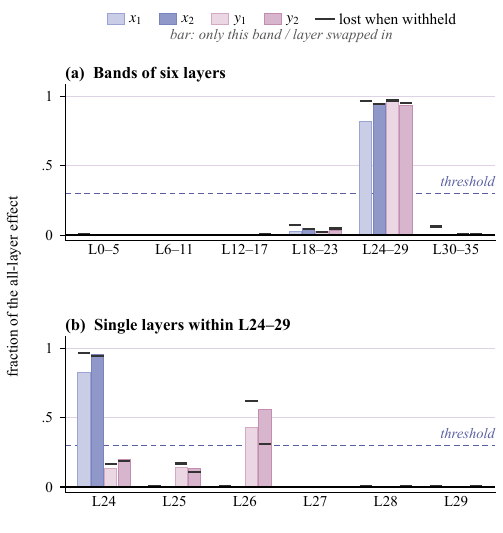}
\caption{\textbf{Layer localization of edge readout in Qwen3-VL-8B.} Fraction of the all-layer shift recovered when swapping the moved image solely within one six-layer band (a) or single layer (b) during $\mathcal{T}_E$ (bars), and fraction lost when withholding only that band or layer (dashes). Horizontal dashed line: pre-registered 0.30 threshold for carrying the edge signal (distinct from the 0.25 residual-stream entry-layer rule in \cref{sec:appendix_impl}).}
\label{fig:layers}
\end{figure}

\paragraph{Readout happens in middle-to-late layers.}
To locate where inside the language model the lookup happens, we patch visual representations within individual layer bands during $\mathcal{T}_E$. Readout is concentrated in middle-to-late language-model layers: in Qwen3-VL-8B, only layers 24--29 recover the full all-layer shift when patched as a single six-layer band, initiating at layer 24 for horizontal edges and layer 26 for vertical edges (\cref{fig:layers}), whereas in Gemma-4-31B readout distributes across layers 35--45. Within these readout layers, the attention centroid of the selected edge heads linearly predicts the written coordinate in Qwen3-VL-8B (slope $0.99$, $r=0.99$, median error 3.8\% of object size vs.\ 5.1\% for the argmax token center).

\section{Implications for readouts, errors, and reliability}
\label{sec:appendix_impsec}

This section gives the full results behind \cref{sec:implications}, in the order of the main text.

\subsection{Readouts before decoding}
\label{sec:appendix_probe}

\paragraph{Readouts before decoding find the object but not its edges.}
Extracting bounding boxes from attention at the final prompt token confirms that pre-decoding representations identify the referred object---centering on it in 91--99\% of samples across the nine core models---yet fail to resolve its boundaries, incurring median edge errors of 10.4--21.0\% of object size versus 1.0--1.9\% for the written box (\cref{tab:predecode}, left). Linear probes trained on the final prompt token's residual stream (Qwen3-VL-8B) exhibit the same ceiling, reaching IoU 0.9 on just 10\% of samples (median edge error 5--7\%, vs.\ 80\% IoU 0.9 for the written box and 20--57\% error for a mean predictor). In contrast, probing the residual stream at each coordinate's own first decoding step recovers that coordinate's value beyond what earlier coordinates predict across all nine core models, emerging 4--14 layers before the entry layer defined in \cref{sec:appendix_impl}.

\begin{table*}[t]
\centering\small
\setlength{\tabcolsep}{4pt}
\begin{tabular}{@{}lccc@{\hspace{10pt}}rcccccc@{}}
\toprule
& \multicolumn{3}{c}{Box read before decoding} & \multicolumn{7}{c}{Attention of a misplaced edge's decoding steps shifted} \\
\cmidrule(lr){2-4}\cmidrule(l){5-11}
& & \multicolumn{2}{c}{Edge error} & & \multicolumn{2}{c}{In correct token} & Error & \multicolumn{3}{c}{Move per token of shift} \\
\cmidrule(lr){3-4}\cmidrule(lr){6-7}\cmidrule(l){9-11}
Model & On object & Read & Written & $n$ & toward & away & closed & toward & away & correct edges \\
\midrule
Qwen3-VL-4B & .98 & .140 & .011 & 152 & .48 & .12 & .78 & .84 & .46 & .57 \\
Qwen3-VL-8B & .95 & .186 & .011 & 1,794 & .32 & .06 & .59 & .72 & .42 & .46 \\
Qwen3-VL-32B & .98 & .114 & .011 & 122 & .32 & .27 & .49 & .67 & .46 & .25 \\
InternVL3.5-2B & .98 & .210 & .014 & 122 & .38 & .08 & 1.08 & 1.19 & .58 & .73 \\
InternVL3.5-8B & .94 & .173 & .010 & 104 & .63 & .07 & .89 & .86 & .56 & .71 \\
InternVL3.5-38B & .99 & .126 & .010 & 90 & .41 & .07 & .73 & .73 & .50 & .70 \\
Gemma-4-E2B & .91 & .162 & .019 & 373 & .33 & .06 & .98 & 1.15 & .62 & .83 \\
Gemma-4-31B & .93 & .113 & .014 & 170 & .37 & .05 & .70 & .86 & .40 & .56 \\
Kimi-VL-A3B & .93 & .104 & .013 & 234 & .28 & .14 & .42 & .95 & .87 & .86 \\
\bottomrule
\end{tabular}
\caption{\textbf{Pre-decoding readouts and decoding-step attention redirection.} Left: boxes extracted from attention at the final prompt token. On object: fraction centered on the target object; Edge error: median error (in object sizes) of the attention-extracted box (Read) versus the written box (Written). Right: shifting $\mathcal{T}_E$ attention on misplaced edges toward the ground-truth edge token versus an equal shift away, across all misplaced edges at any IoU (\cref{fig:redirect} restricts to IoU $\ge 0.5$, hence smaller $n$). In correct token: fraction landing in the true edge token; Error closed: reduction toward the true coordinate as a fraction of initial error; Move per token of shift: displacement in token widths for misplaced edges (toward/away) and for already-correct edges.}
\label{tab:predecode}
\end{table*}

\subsection{Errors and how a finer grid fixes them}
\label{sec:appendix_failure}\label{sec:appendix_grid}

\paragraph{A misplaced edge reads the wrong token and moves back when its attention is redirected.}
When a model writes an edge in the wrong visual token, it is reading the position of that wrong token rather than failing to format the true edge: across Qwen3-VL-8B, InternVL3.5-8B, and Gemma-4-31B, warping the true object edge during $\mathcal{T}_E$ leaves a misplaced edge unchanged whereas warping the region around the written coordinate moves it, and $\mathcal{T}_E$ attention on wrong-token edges in Qwen3-VL-8B peaks at the written token five times as often as at the true edge token (52\% vs.\ 9\%). Shifting $\mathcal{T}_E$ attention weights toward the true edge token therefore brings misplaced edges back toward it across all IoU regimes (\cref{tab:predecode}, right; in Kimi-VL, shifting across all layers similarly favors the toward direction, 0.21 vs.\ 0.11). While already-correct edges also respond to attention shifts (moving by at least half the shift in 16 of 27 model--edge pairs), they move significantly less per token of shift than misplaced edges in seven of the nine models (95\% intervals excluding zero across 14k--25k correct edges per model). Oracle replacement underscores the practical impact of these search errors: snapping only wrong-token edges ($\ge 1$ token off) to the true edge within correctly targeted boxes raises Acc@0.9 by 7--14 points (\cref{tab:failure}).

\paragraph{A finer visual grid helps mainly by fixing wrong-token edges.}
To give each model a finer visual grid, we upscale images $2\times$ in Qwen3-VL and Kimi-VL, raise the token budget $4\times$ in Gemma-4-31B ($2\times$ in E2B), and double the tile grid per axis in InternVL3.5. The finer grid raises Acc@0.9 by 4.6--6.8 points on paired parsable boxes (4.5--6.5 points overall) across the five models in the upper block of \cref{tab:grid}. Between 70\% and 92\% of this improvement comes from repairing the 12--16\% of edges that originally landed in the wrong visual token, whereas already-correct edges change by only $-1.3$ to $+1.5$ points. In Gemma-4-E2B, gains on wrong-token edges ($+4.0$) are offset by degradation on correct edges ($-5.4$), while in InternVL3.5 doubling the tile count beyond its 12-tile default leaves its global thumbnail unchanged, yielding near-zero gain on wrong-token edges ($-0.8$ to $+0.5$) while degrading correct edges by 9--20 points of Acc@0.9.

\begin{figure}[tbp]
\centering
\includegraphics[width=\linewidth]{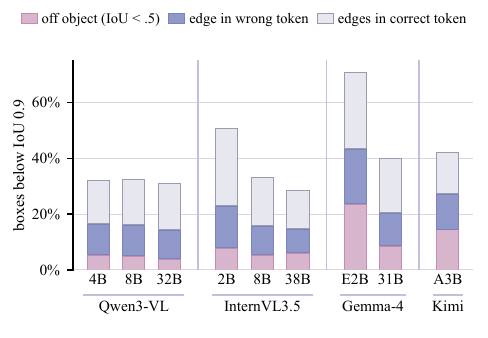}
\caption{\textbf{Breakdown of boxes below IoU 0.9} across the 17,849 Ref-L4-verified RefCOCO samples per model: distractor-object errors (IoU $< 0.5$), boxes on the target object with at least one edge in the wrong visual token, and boxes with all four edges inside the correct visual token (IoU 0.5--0.9); 95\% bootstrap intervals are within $\pm 1$ point.}
\label{fig:closure}
\end{figure}

\paragraph{Choosing the wrong object can still be undone while the coordinates are written.}
At coarse precision (IoU $< 0.5$), roughly half of all failures (44--65\%) occur because the box lands on another instance of the referred category, whereas at high precision (IoU 0.9) distractor objects account for at most 19\% of the accuracy loss (\cref{tab:failure}, left; \cref{fig:closure}). To test whether these object-level errors are fixed before decoding, we take predictions that landed on another instance of the same category (470--755 boxes across Qwen3-VL-8B, -32B, and InternVL3.5-8B) and mask that instance's visual tokens ($-\infty$ attention logits across all layers) solely during the coordinates' decoding steps. Then 22.4--27.0\% of the boxes shift onto the true target object (reaching IoU $\ge 0.5$), compared with just 2.0--3.0\% when masking equally many random background tokens (McNemar $p < 10^{-21}$). Masking the distractor during both prefill and decoding recovers an additional 11--35 points over prefill masking alone, while masking the selected target in accurate predictions diverts only 4.4\% to another instance (Qwen3-VL-8B), showing that object choice remains open during $\mathcal{T}_E$.

\begin{figure*}[t]
\centering
\includegraphics[width=0.66\textwidth]{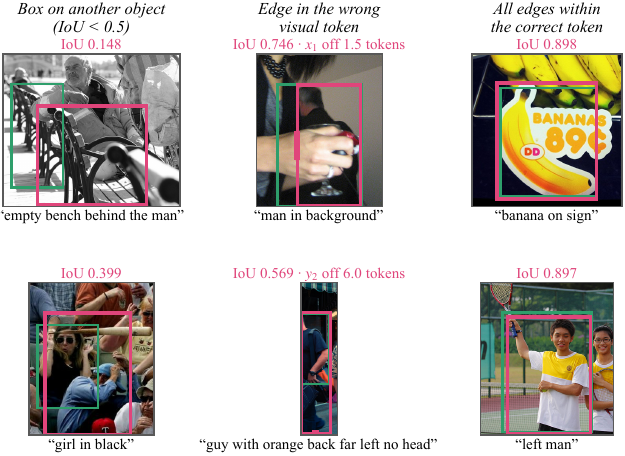}
\caption{\textbf{Grounding failures stratified by edge landing, unselected random examples} (Qwen3-VL-8B on Ref-L4-verified annotations; two per category of \cref{fig:closure}). Green: ground truth; pink: written box; tick mark: edge displaced by at least one visual token.}
\label{fig:ex_fail}
\end{figure*}

\paragraph{Edges in the correct token miss mostly on thin parts and loose labels.}
For the remaining errors where every edge already lands inside the correct visual token (60--73\% of misses in IoU 0.5--0.9; \cref{tab:failure}, right; unselected examples in \cref{fig:ex_fail}), imprecision stems from sparse visual evidence within the patch: 51--55\% of missed edges fall on thin objects that cover less than a tenth of the edge, roughly twice the rate for accurate edges (23--29\%). These sub-token misses are shared across model families---when one model misses an edge by $>10\%$ of object size, another family misses the same edge in the same direction in 54--59\% of cases---and frequently reflect ground-truth boundary ambiguity: a manual audit of 200 Qwen3-VL-8B boxes on Ref-L4-verified samples ($\kappa=0.67$) found that while 71\% of errors below IoU 0.5 are clear model failures, only 47\% of near misses at IoU 0.5--0.75 and 30\% at IoU 0.75--0.8 are unambiguous model errors.

\begin{table*}[t]
\centering\footnotesize
\setlength{\tabcolsep}{3pt}
\begin{tabular*}{\textwidth}{@{\extracolsep{\fill}}llccccc@{}}
\toprule
Model & Finer grid & Acc@0.9, all & Gain, paired & Wrong-token edges & From wrong token & From correct token \\
\midrule
Qwen3-VL-4B & 2$\times$ px, 4$\times$ tokens & 67.6 $\to$ 72.2 & \cellcolor{tabhi!15}+4.6 [3.7, 5.4] & 11.9\% & \cellcolor{tabhi!15}+4.2 [3.7, 4.7] & $-$0.7 [$-$1.3, 0.0] \\
Qwen3-VL-8B & 2$\times$ px, 4$\times$ tokens & 67.3 $\to$ 72.4 & \cellcolor{tabhi!15}+5.1 [4.3, 5.9] & 12.0\% & \cellcolor{tabhi!15}+4.0 [3.5, 4.5] & +0.1 [$-$0.5, 0.7] \\
Qwen3-VL-32B & 2$\times$ px, 4$\times$ tokens & 68.7 $\to$ 74.5 & \cellcolor{tabhi!15}+5.8 [4.9, 6.6] & 12.0\% & \cellcolor{tabhi!15}+4.0 [3.5, 4.5] & +0.8 [0.1, 1.3] \\
Kimi-VL-A3B & 2$\times$ px, 2.7$\times$ tokens & 59.4 $\to$ 63.8 & \cellcolor{tabhi!15}+5.3 [4.5, 6.3] & 16.1\% & \cellcolor{tabhi!15}+4.8 [4.3, 5.4] & $-$1.3 [$-$2.0, $-$0.6] \\
Gemma-4-31B & 4$\times$ tokens & 55.8 $\to$ 62.3 & \cellcolor{tabhi!15}+6.8 [5.9, 7.7] & 13.8\% & \cellcolor{tabhi!15}+4.9 [4.4, 5.5] & +1.5 [0.7, 2.2] \\
\midrule
Gemma-4-E2B & 2$\times$ tokens & 28.8 $\to$ 28.8 & +0.3 [$-$0.7, 1.3] & 17.9\% & +4.0 [3.5, 4.5] & $-$5.4 [$-$6.3, $-$4.6] \\
InternVL3.5-2B & 4$\times$ tiles & 45.6 $\to$ 36.3 & $-$9.3 [$-$11.3, $-$7.2] & 31.2\% & +0.5 [$-$0.9, 2.0] & $-$9.7 [$-$11.1, $-$8.2] \\
InternVL3.5-8B & 4$\times$ tiles & 62.9 $\to$ 50.4 & $-$12.6 [$-$14.9, $-$10.3] & 24.7\% & $-$0.7 [$-$2.1, 0.8] & $-$12.3 [$-$14.0, $-$10.6] \\
InternVL3.5-38B & 4$\times$ tiles & 66.9 $\to$ 47.2 & $-$19.7 [$-$22.4, $-$17.4] & 22.6\% & $-$0.8 [$-$2.2, 0.5] & $-$18.1 [$-$20.1, $-$16.1] \\
\bottomrule
\end{tabular*}
\caption{\textbf{A finer visual grid fixes edges in the wrong visual token.} Acc@0.9 (all): all clean samples (17,849; InternVL3.5 2,000), an unparsable output counted as a miss. Gain: Acc@0.9 change in points over samples with a box in both runs. Each edge of the box before the change is classed on the model's own grid as in the wrong token or in the correct token (boxes with IoU $\ge 0.5$; the rest is off the object); \emph{from} a class: the gain lost when that class's edges are put back to their values before the change. Brackets: 95\% intervals over images. Gemma-4: 280 default tokens raised to 1,120 (31B) or 560 (E2B); InternVL3.5: tile grid doubled per axis, up to 48 tiles against a default maximum of 12. Kimi-VL writes boxes in several formats; a more permissive parser gives it a paired gain of +5.0 [4.2, 5.9], with +4.8 from wrong-token edges. Top: models whose accuracy rises; bottom: models whose accuracy does not.}
\label{tab:grid}
\end{table*}

\begin{table*}[t]
\centering\small
\setlength{\tabcolsep}{4pt}
\begin{tabular}{@{}lccccc@{\hspace{10pt}}ccccc@{}}
\toprule
& \multicolumn{2}{c}{Accuracy} & \multicolumn{3}{c}{Where the loss comes from} & \multicolumn{5}{c}{Missed edges in boxes with IoU 0.5--0.9} \\
\cmidrule(lr){2-3}\cmidrule(lr){4-6}\cmidrule(l){7-11}
& & & \multicolumn{2}{c}{other object} & wrong & within & \multicolumn{4}{c}{on a thin part} \\
\cmidrule(lr){4-5}\cmidrule(l){8-11}
Model & Acc@.5 & Acc@.9 & @.5 & @.9 & token & token & missed & correct & inside & outside \\
\midrule
Qwen3-VL-4B & 92 & 64 & 57 & 10 & 36 & 65 & 54 & 28 & 63 & 46 \\
Qwen3-VL-8B & 92 & 64 & 57 & 9 & 35 & 66 & 54 & 28 & 64 & 45 \\
Qwen3-VL-32B & 94 & 66 & 53 & 7 & 33 & 68 & 55 & 28 & 66 & 44 \\
InternVL3.5-2B & 89 & 46 & 51 & 8 & 26 & 73 & 53 & 25 & 59 & 44 \\
InternVL3.5-8B & 92 & 63 & 52 & 8 & 31 & 69 & 55 & 28 & 63 & 45 \\
InternVL3.5-38B & 92 & 68 & 64 & 10 & 33 & 66 & 53 & 29 & 60 & 46 \\
Gemma-4-E2B & 70 & 26 & 65 & 19 & 32 & 69 & 51 & 23 & 58 & 43 \\
Gemma-4-31B & 84 & 53 & 44 & 7 & 31 & 68 & 52 & 28 & 64 & 39 \\
Kimi-VL-A3B & 80 & 53 & 53 & 10 & 40 & 60 & 53 & 26 & 62 & 45 \\
\bottomrule
\end{tabular}
\caption{\textbf{Decomposition of grounding errors} (\%; Acc@$k$ on all RefCOCO expressions; failure breakdown on Ref-L4-verified annotations). Other object @.5: share of IoU $<0.5$ failures landing on a distractor object; @.9: share of Acc@0.9 loss attributable to distractor objects; wrong token: share of Acc@0.9 loss recovered by snapping only wrong-token edges ($\ge 1$ token off) to the true edge (oracle upper bound). Missed edges (within IoU 0.5--0.9 boxes): percentage lying within one visual token of the true edge, and percentage falling on a thin object ($<10\%$ of the edge in the COCO mask) for missed versus accurate edges; the last two columns split misses by whether they fall inside or outside the ground-truth box.}
\label{tab:failure}
\end{table*}

\subsection{Steering, the suspicion score, and selective re-encoding}
\label{sec:appendix_quality}

\paragraph{Steering or supervising the attention does not improve boxes.}
Because $\mathcal{T}_E$ attention already peaks on the visual token corresponding to the coordinate the model is about to write, reinforcing that attention without external knowledge of the true edge token cannot point the model to a better location. Adding $+4$ to the visual attention logits around the model's initial edge prediction during $\mathcal{T}_E$ leaves accuracy unchanged on 1,991 boxes with initial IoU 0.5--0.8 ($\Delta\text{IoU} = +0.002$ $[-0.003, 0.007]$) while pushing 3.5\% of accurate boxes (103 of 2,972) below IoU 0.8. Similarly, fine-tuning Qwen3-VL-8B with LoRA (rank 16, 1,500 steps on 24,000 image-disjoint RefCOCO train expressions; loss weight tuned on 1,000 held-out val samples) with an auxiliary loss pulling $\mathcal{T}_E$ attention onto the ground-truth edge strip slightly reduces test Acc@0.9 across 56,457 expressions of RefCOCO, RefCOCO+, and RefCOCOg relative to standard LoRA fine-tuning: by 1.47 points $[1.23, 1.71]$ when constraining all layers, and by 0.58 points $[0.36, 0.79]$ when constraining only the selected edge heads.

\paragraph{The attention--coordinate distance flags failed boxes and guides selective re-encoding.}
Because each coordinate is read from where $\mathcal{T}_E$ attention lands, disagreement between the attended visual centroid and the written coordinate flags failed predictions (IoU $< 0.5$) without the ground-truth box. The suspicion score averages, across the four coordinates, the distance between the attended visual centroid and the written coordinate, normalized by the predicted box's size along that axis; for each coordinate, the centroid averages the 20 heads that best discriminate failed from accurate boxes at the first-digit step on RefCOCO val. The score is then evaluated once on the Ref-L4-verified splits of RefCOCO testA and testB (8,790--8,986 boxes per model). Across all three evaluated families (Qwen3-VL-8B, InternVL3.5-8B, and Gemma-4-31B), this suspicion score outperforms output digit confidence by $+0.089$ to $+0.115$ AUROC (0.768--0.821 vs.\ 0.653--0.733; differences $+0.105$, $+0.089$ $[0.055, 0.123]$, and $+0.115$ $[0.083, 0.149]$). All fifteen head-readout variants beat digit confidence in InternVL3.5 and Gemma-4. Although smaller boxes fail more often---allowing predicted box size alone to reach 0.604--0.750 AUROC---regressing out box size leaves the suspicion score informative across all three models (0.634--0.795 AUROC). In Qwen3-VL-8B, abstaining on the 20\% most suspicious boxes halves the failure rate among retained predictions (from 5.6\% to 2.8\%, vs.\ 4.1\% under digit confidence). We also compare with multi-sample and attention-based baselines. Computed from a single forward pass, the score matches eight-sample self-consistency on failure detection (which is stronger only on tight-versus-loose boxes) and outperforms a faithful reimplementation of the multi-object Propose and Attend metric~\cite{proposeattend2026} on single-object referring across RefCOCO, RefCOCO+, and RefCOCOg (0.77--0.79 vs.\ 0.63--0.65 AUROC). At the single-edge level, it likewise beats digit probability (0.715 vs.\ 0.615 AUROC, with 40\% of bottom-decile edges being true errors), and routing only the 20\% or 30\% most suspicious boxes to the finer visual grid recovers substantially more of the full finer-grid Acc@0.9 gain than random routing in both Qwen3-VL-8B and Gemma-4-31B (\cref{tab:selective}).

\begin{table}[tbp]
\centering\small
\begin{tabular*}{\columnwidth}{@{\extracolsep{\fill}}lcccc@{}}
\toprule
Model & Boxes & Score & Random & Score$-$random \\
\midrule
Qwen3-VL-8B & 20\% & \cellcolor{tabhi!20}.37 & .20 & .17 [.07, .26] \\
 & 30\% & \cellcolor{tabhi!30}.50 & .29 & .21 [.10, .31] \\
Gemma-4-31B & 20\% & .29 & .20 & .09 [.01, .18] \\
 & 30\% & .42 & .31 & .11 [.01, .22] \\
\bottomrule
\end{tabular*}
\caption{\textbf{Selective re-encoding on the finer grid.} Fraction of the full finer-grid Acc@0.9 gain recovered when re-encoding only the 20\% or 30\% most suspicious predictions (Score) versus an equal budget of randomly chosen predictions (Random, mean of 20 draws); 95\% bootstrap intervals over images.}
\label{tab:selective}
\end{table}

\section{GUI screenshots}
\label{sec:appendix_gui}

\paragraph{GUI elements are located by the same stepwise lookup.}
To verify that stepwise visual lookup holds outside natural photography, we evaluate one representative model from each of three families---Qwen3-VL-8B, InternVL3.5-8B, and Gemma-4-31B---on ScreenSpot-v2~\cite{wu2024osatlas} (1,272 desktop, mobile, and web UI elements) at native resolution using each model's standard grounding prompt and greedy decoding. Applying the exact RefCOCO intervention protocol (\cref{sec:method}) to accurately grounded UI elements at least 64 pixels wide (397, 252, and 273 elements across 299, 208, and 218 screenshots; \cref{tab:gui}) reproduces every signature of the lookup mechanism. Across all three families, GUI coordinates follow edges displaced during $\mathcal{T}_E$ (0.48--0.69 pooled; reaching 0.74, 0.76, and 0.87 across desktop, mobile, and web interfaces for $x_2$ in Qwen3-VL-8B) while remaining invariant to displacements confined before $\mathcal{T}_E$ ($\le 0.012$) or applied to the opposite edge ($\le 0.03$). Likewise, written coordinates follow shifts of the vision encoder's positional encoding (slopes 0.63--0.97) rather than the language model's position ids (slopes within $\pm 0.008$). Gemma-4-31B shows a lower slope on screenshots than on RefCOCO (0.63 vs.\ 0.93).

\begin{table}[tbp]
\centering\footnotesize
\setlength{\tabcolsep}{2pt}
\begin{tabular*}{\columnwidth}{@{\extracolsep{\fill}}lccc@{}}
\toprule
Test & Qwen3-VL-8B & InternVL3.5-8B & Gemma-4-31B \\
\midrule
Own steps & \cellcolor{tabhi!30}.69 & \cellcolor{tabhi!25}.58 & \cellcolor{tabhi!20}.48 \\
 & {\scriptsize[.66, .72]} & {\scriptsize[.53, .64]} & {\scriptsize[.44, .52]} \\
Before only & .006 & .005 & .012 \\
 & {\scriptsize[$-$.003, .016]} & {\scriptsize[$-$.024, .032]} & {\scriptsize[$-$.008, .026]} \\
Opposite edge & .03 & .001 & $-$.015 \\
 & {\scriptsize[$-$.01, .09]} & {\scriptsize[$-$.027, .039]} & {\scriptsize[$-$.029, $-$.001]} \\
Vision slope & \cellcolor{tabhi!40}.97 & \cellcolor{tabhi!35}.88 & \cellcolor{tabhi!25}.63 \\
 & {\scriptsize[.93, 1.02]} & {\scriptsize[.84, .93]} & {\scriptsize[.59, .68]} \\
Pos.\ id slope & .001 & $-$.008 & $-$.003 \\
 & {\scriptsize[.000, .003]} & {\scriptsize[$-$.016, $-$.001]} & {\scriptsize[$-$.007, .001]} \\
\midrule
Elements & 397 & 252 & 273 \\
Screenshots & 299 & 208 & 218 \\
\bottomrule
\end{tabular*}
\caption{\textbf{Generalization to GUI screenshots (ScreenSpot-v2).} Share of the edge move followed when shifted solely during $\mathcal{T}_E$ (Own steps), solely before $\mathcal{T}_E$ (Before only), or on the opposite edge, alongside positional-shift slopes for the vision encoder's positional encoding (Vision slope) and language-model position ids (Pos.\ id slope). Pooled over the three coordinates written after the first in each model's native order; 95\% bootstrap intervals over screenshots in brackets.}
\label{tab:gui}
\end{table}


\begin{thebibliography}{37}
\providecommand{\natexlab}[1]{#1}
\providecommand{\url}[1]{\texttt{#1}}
\expandafter\ifx\csname urlstyle\endcsname\relax
  \providecommand{\doi}[1]{doi: #1}\else
  \providecommand{\doi}{doi: \begingroup \urlstyle{rm}\Url}\fi

\bibitem[Chen et~al.(2024{\natexlab{a}})Chen, Wei, Zhao, Song, Wu, Peng, Chan,
  and Zhang]{refl4}
Jierun Chen, Fangyun Wei, Jinjing Zhao, Sizhe Song, Bohuai Wu, Zhuoxuan Peng,
  S.-H.~Gary Chan, and Hongyang Zhang.
\newblock Revisiting referring expression comprehension evaluation in the era
  of large multimodal models.
\newblock \emph{arXiv preprint arXiv:2406.16866}, 2024{\natexlab{a}}.

\bibitem[Chen et~al.(2024{\natexlab{b}})Chen, Zhao, Liu, Bai, Lin, Zhou, and
  Chang]{fastv2024}
Liang Chen, Haozhe Zhao, Tianyu Liu, Shuai Bai, Junyang Lin, Chang Zhou, and
  Baobao Chang.
\newblock An image is worth 1/2 tokens after layer 2: Plug-and-play inference
  acceleration for large vision-language models.
\newblock In \emph{Computer Vision -- ECCV 2024: 18th European Conference on
  Computer Vision}, pages 19--35, Milan, Italy, September 2024{\natexlab{b}}.
  Springer Nature Switzerland.
\newblock Conference held September 29--October 4, 2024.

\bibitem[Chen et~al.(2022)Chen, Saxena, Li, Fleet, and Hinton]{pix2seq2022}
Ting Chen, Saurabh Saxena, Lala Li, David~J. Fleet, and Geoffrey Hinton.
\newblock Pix2seq: A language modeling framework for object detection.
\newblock In \emph{Proceedings of the Tenth International Conference on
  Learning Representations}, pages 22604--22620, Virtual conference, April
  2022. Curran Associates, Inc.

\bibitem[Chien et~al.(2025)Chien, Lin, Tsai, Lai, Chen, and Sun]{gap2025}
Tzu-Chun Chien, Chieh-Kai Lin, Shiang-Feng Tsai, Ruei-Chi Lai, Hung-Jen Chen,
  and Min Sun.
\newblock Grounding-aware token pruning: Recovering from drastic performance
  drops in visual grounding caused by pruning.
\newblock \emph{arXiv preprint arXiv:2506.21873}, 2025.

\bibitem[Cho and Kim(2026)]{revisit2025}
Beomsik Cho and Jaehyung Kim.
\newblock Revisit what you see: Revealing visual semantics in vision tokens to
  guide {LVLM} decoding.
\newblock In \emph{Proceedings of the 64th Annual Meeting of the Association
  for Computational Linguistics (Volume 1: Long Papers)}, pages 5794--5824, San
  Diego, California, United States, July 2026. Association for Computational
  Linguistics.

\bibitem[{Gemma Team}(2026)]{gemma2025}
{Gemma Team}.
\newblock Gemma 4 technical report.
\newblock \emph{arXiv preprint arXiv:2607.02770}, 2026.

\bibitem[Gupta et~al.(2026)Gupta, Gandhi, and Tapaswi]{otat2026}
Varun Gupta, Vineet Gandhi, and Makarand Tapaswi.
\newblock Attending to multimodal generation one token at a time.
\newblock \emph{arXiv preprint arXiv:2607.03738}, 2026.

\bibitem[Juanico(2026)]{juanico2026}
Drandreb~Earl Juanico.
\newblock Readout is not recovery: Dissociating coordinate emission from
  visual-corruption repair in vision-language models.
\newblock \emph{arXiv preprint arXiv:2609.32757}, 2026.

\bibitem[Kang et~al.(2025)Kang, Kim, Kim, and Hwang]{kang2025localization}
Seil Kang, Jinyeong Kim, Junhyeok Kim, and Seong~Jae Hwang.
\newblock Your large vision-language model only needs a few attention heads for
  visual grounding.
\newblock In \emph{Proceedings of the IEEE/CVF Conference on Computer Vision
  and Pattern Recognition}, pages 9339--9350, Nashville, Tennessee, United
  States, June 2025.

\bibitem[Kim et~al.(2026)Kim, Kim, Kim, Lee, and Park]{dstp2026}
Jiwan Kim, Kibum Kim, Wonjoong Kim, Byung-Kwan Lee, and Chanyoung Park.
\newblock Why and when visual token pruning fails? a study on relevant visual
  information shift in {MLLMs} decoding.
\newblock \emph{arXiv preprint arXiv:2604.12358}, 2026.

\bibitem[{Kimi Team}(2025)]{kimivl2025}
{Kimi Team}.
\newblock {Kimi-VL} technical report.
\newblock \emph{arXiv preprint arXiv:2504.07491}, 2025.

\bibitem[Levy and Geva(2025)]{levy2025base10}
Amit~Arnold Levy and Mor Geva.
\newblock Language models encode numbers using digit representations in base
  10.
\newblock In \emph{Proceedings of the 2025 Conference of the Nations of the
  Americas Chapter of the Association for Computational Linguistics: Human
  Language Technologies (Volume 2: Short Papers)}, pages 457--472, Albuquerque,
  New Mexico, United States, April 2025. Association for Computational
  Linguistics.

\bibitem[Li et~al.(2026)Li, Wang, Zhao, Du, Li, Ren, Wong, See, Luo, Duan,
  Minervini, and Song]{mmretrieval2026}
Aaron Branson~Cigres Li, Zhaowei Wang, Yu Zhao, Yiming Du, Haobo Li, Xiyu Ren,
  Ginny Wong, Simon See, Lishu Luo, Haodong Duan, Pasquale Minervini, and
  Yangqiu Song.
\newblock Can retrieval heads see images? multimodal retrieval heads in
  long-context vision-language models.
\newblock In \emph{Proceedings of the 2026 Conference on Empirical Methods in
  Natural Language Processing}, pages 28801--28818, Budapest, Hungary, October
  2026. Association for Computational Linguistics.

\bibitem[Lin et~al.(2026{\natexlab{a}})Lin, Shen, Li, Nie, Yu, Li, and
  Li]{prefillgui2026}
Jiaping Lin, Fei Shen, Junzhe Li, Ping Nie, Fei Yu, Ming Li, and Haizhou Li.
\newblock What happens before decoding? prefill determines {GUI} grounding in
  {VLMs}.
\newblock \emph{arXiv preprint arXiv:2605.12549}, 2026{\natexlab{a}}.

\bibitem[Lin et~al.(2026{\natexlab{b}})Lin, Li, Xing, He, Cui, Li, Ding, Zhou,
  and Tang]{dynamicretrieval2026}
Yuping Lin, Zitao Li, Yue Xing, Pengfei He, Yingqian Cui, Yaliang Li, Bolin
  Ding, Jingren Zhou, and Jiliang Tang.
\newblock Retrieval heads are dynamic.
\newblock In \emph{Proceedings of the 64th Annual Meeting of the Association
  for Computational Linguistics (Volume 1: Long Papers)}, pages 15710--15729,
  San Diego, California, United States, July 2026{\natexlab{b}}. Association
  for Computational Linguistics.

\bibitem[Long et~al.(2022)Long, Qin, Panteleev, Bissacco, Fujii, and
  Raptis]{long2022hiertext}
Shangbang Long, Siyang Qin, Dmitry Panteleev, Alessandro Bissacco, Yasuhisa
  Fujii, and Michalis Raptis.
\newblock Towards end-to-end unified scene text detection and layout analysis.
\newblock In \emph{Proceedings of the IEEE/CVF Conference on Computer Vision
  and Pattern Recognition}, pages 1049--1059, New Orleans, Louisiana, United
  States, June 2022.

\bibitem[Ma(2026)]{lfpr2026}
Bo Ma.
\newblock Where grounding accuracy lives on the {IoU} curve: Label-free
  inference-time boundary refinement.
\newblock \emph{arXiv preprint arXiv:2608.19553}, 2026.

\bibitem[Mao et~al.(2016)Mao, Huang, Toshev, Camburu, Yuille, and
  Murphy]{mao2015refcocog}
Junhua Mao, Jonathan Huang, Alexander Toshev, Oana Camburu, Alan Yuille, and
  Kevin Murphy.
\newblock Generation and comprehension of unambiguous object descriptions.
\newblock In \emph{Proceedings of the IEEE Conference on Computer Vision and
  Pattern Recognition}, pages 11--20, Las Vegas, Nevada, United States, June
  2016.

\bibitem[Palit et~al.(2023)Palit, Pandey, Arora, and Liang]{palit2023}
Vedant Palit, Rohan Pandey, Aryaman Arora, and Paul~Pu Liang.
\newblock Towards vision-language mechanistic interpretability: A causal
  tracing tool for {BLIP}.
\newblock In \emph{Proceedings of the IEEE/CVF International Conference on
  Computer Vision Workshops}, pages 2856--2861, Paris, France, October 2023.

\bibitem[Park et~al.(2026)Park, Choi, Lee, and Sung]{vrh2026}
Chanho Park, Daehyeon Choi, Jihyun Lee, and Minhyuk Sung.
\newblock Retrieval heads meet vision: Uncovering how {VLMs} locate and extract
  visual information.
\newblock \emph{arXiv preprint arXiv:2608.27417}, 2026.

\bibitem[{Qwen Team}(2025)]{qwen2025}
{Qwen Team}.
\newblock {Qwen3-VL} technical report.
\newblock \emph{arXiv preprint arXiv:2511.21631}, 2025.

\bibitem[Salazar et~al.(2026)Salazar, Frank, Oneata, Elliott, and
  Fierro]{pathways2026}
Israfel Salazar, Stella Frank, Dan Oneata, Desmond Elliott, and Constanza
  Fierro.
\newblock Pathways of visual information flow in vision-language models.
\newblock \emph{arXiv preprint arXiv:2607.03358}, 2026.

\bibitem[Schauml{\"o}ffel et~al.(2026)Schauml{\"o}ffel, Vilas, and
  Roig]{schaumloffel2026}
Timothy Schauml{\"o}ffel, Martina~G. Vilas, and Gemma Roig.
\newblock Mechanisms of object localization in vision--language models.
\newblock In \emph{Proceedings of the IEEE/CVF Conference on Computer Vision
  and Pattern Recognition}, pages 31356--31365, Denver, Colorado, United
  States, June 2026.

\bibitem[Shalam et~al.(2026)Shalam, Ben~Baruch, Ben~Cohen, and
  Remez]{proposeattend2026}
Daniel Shalam, Emanuel Ben~Baruch, Avi Ben~Cohen, and Tal Remez.
\newblock Propose and attend: Training-free {MLLM} grounding confidence via
  multi-token localized attention.
\newblock \emph{arXiv preprint arXiv:2607.05978}, 2026.

\bibitem[Shen et~al.(2025)Shen, Liu, Li, Fang, Ma, Liao, Shen, Zhang, Zhao,
  Zhang, Xu, and Zhao]{vlmr12025}
Haozhan Shen, Peng Liu, Jingcheng Li, Chunxin Fang, Yibo Ma, Jiajia Liao,
  Qiaoli Shen, Zilun Zhang, Kangjia Zhao, Qianqian Zhang, Ruochen Xu, and
  Tiancheng Zhao.
\newblock {VLM-R1}: A stable and generalizable {R1}-style large vision-language
  model.
\newblock \emph{arXiv preprint arXiv:2504.07615}, 2025.

\bibitem[Talha(2026)]{locus2026}
Muhammad Talha.
\newblock {LOCUS}: Locate once, check until settled. draft-and-verify visual
  grounding with a box head and coordinate-token verification.
\newblock \emph{arXiv preprint arXiv:2610.35053}, 2026.

\bibitem[Tao et~al.(2026)Tao, Wang, Cai, Luo, Han, and Tang]{tao2026vpsg}
Xingjian Tao, Yiwei Wang, Yujun Cai, Yihong Luo, Kai Han, and Jing Tang.
\newblock Mitigating coordinate prediction bias from positional encoding
  failures.
\newblock In \emph{Findings of the Association for Computational Linguistics:
  ACL 2026}, 2026.

\bibitem[Wang et~al.(2026)Wang, Liu, Kuang, Wei, Liu, Li, Man, Chen, Tao, Liu,
  Kautz, Zhang, and Yu]{wang2026locateanything}
Shihao Wang, Shilong Liu, Yuanguo Kuang, Xinyu Wei, Yangzhou Liu, Zhiqi Li,
  Yunze Man, Guo Chen, Andrew Tao, Guilin Liu, Jan Kautz, Lei Zhang, and
  Zhiding Yu.
\newblock {LocateAnything}: Fast and high-quality vision-language grounding
  with parallel box decoding.
\newblock \emph{arXiv preprint arXiv:2605.27365}, 2026.

\bibitem[Wang et~al.(2025)Wang, Gao, Gu, Pu, Cui, Wei, Liu, Jing, Ye, Shao,
  Wang, Chen, Zhang, Yang, Wang, Wei, Yin, Li, Cui, Chen, Ding, Tian, Wu, Xie,
  Li, Yang, Duan, Wang, Hou, Hao, Zhang, Li, Zhao, Duan, Deng, Fu, He, Wang,
  He, Shi, He, Xiong, Lv, Wu, Shao, Zhang, Deng, Qi, Ge, Guo, Zhang, Zhang,
  Cao, Lin, Tang, Gao, Huang, Gu, Lyu, Tang, Wang, Lv, Ouyang, Wang, Dou, Zhu,
  Lu, Lin, Dai, Su, Zhou, Chen, Qiao, Wang, and Luo]{internvl35}
Weiyun Wang, Zhangwei Gao, Lixin Gu, Hengjun Pu, Long Cui, Xingguang Wei,
  Zhaoyang Liu, Linglin Jing, Shenglong Ye, Jie Shao, Zhaokai Wang, Zhe Chen,
  Hongjie Zhang, Ganlin Yang, Haomin Wang, Qi Wei, Jinhui Yin, Wenhao Li, Erfei
  Cui, Guanzhou Chen, Zichen Ding, Changyao Tian, Zhenyu Wu, Jingjing Xie,
  Zehao Li, Bowen Yang, Yuchen Duan, Xuehui Wang, Zhi Hou, Haoran Hao, Tianyi
  Zhang, Songze Li, Xiangyu Zhao, Haodong Duan, Nianchen Deng, Bin Fu, Yinan
  He, Yi Wang, Conghui He, Botian Shi, Junjun He, Yingtong Xiong, Han Lv, Lijun
  Wu, Wenqi Shao, Kaipeng Zhang, Huipeng Deng, Biqing Qi, Jiaye Ge, Qipeng Guo,
  Wenwei Zhang, Songyang Zhang, Maosong Cao, Junyao Lin, Kexian Tang, Jianfei
  Gao, Haian Huang, Yuzhe Gu, Chengqi Lyu, Huanze Tang, Rui Wang, Haijun Lv,
  Wanli Ouyang, Limin Wang, Min Dou, Xizhou Zhu, Tong Lu, Dahua Lin, Jifeng
  Dai, Weijie Su, Bowen Zhou, Kai Chen, Yu Qiao, Wenhai Wang, and Gen Luo.
\newblock {InternVL3.5}: Advancing open-source multimodal models in
  versatility, reasoning, and efficiency.
\newblock \emph{arXiv preprint arXiv:2508.18265}, 2025.

\bibitem[Wu et~al.(2025)Wu, Wang, Xiao, Peng, and Fu]{wu2024retrievalhead}
Wenhao Wu, Yizhong Wang, Guangxuan Xiao, Hao Peng, and Yao Fu.
\newblock Retrieval head mechanistically explains long-context factuality.
\newblock In \emph{Proceedings of the Thirteenth International Conference on
  Learning Representations}, pages 33762--33775, Singapore, April 2025. Curran
  Associates, Inc.

\bibitem[Wu et~al.(2024)Wu, Wu, Xu, Wang, Sun, Jia, Cheng, Ding, Chen, Liang,
  and Qiao]{wu2024osatlas}
Zhiyong Wu, Zhenyu Wu, Fangzhi Xu, Yian Wang, Qiushi Sun, Chengyou Jia, Kanzhi
  Cheng, Zichen Ding, Liheng Chen, Paul~Pu Liang, and Yu Qiao.
\newblock {OS-ATLAS}: A foundation action model for generalist {GUI} agents.
\newblock \emph{arXiv preprint arXiv:2410.23218}, 2024.

\bibitem[Xiao et~al.(2024)Xiao, Wu, Xu, Dai, Hu, Lu, Zeng, Liu, and
  Yuan]{xiao2024florence2}
Bin Xiao, Haiping Wu, Weijian Xu, Xiyang Dai, Houdong Hu, Yumao Lu, Michael
  Zeng, Ce Liu, and Lu Yuan.
\newblock {Florence-2}: Advancing a unified representation for a variety of
  vision tasks.
\newblock In \emph{Proceedings of the IEEE/CVF Conference on Computer Vision
  and Pattern Recognition}, pages 5109--5120, Seattle, Washington, United
  States, June 2024.

\bibitem[Yang et~al.(2022)Yang, Gan, Wang, Hu, Ahmed, Liu, Lu, and
  Wang]{yang2022unitab}
Zhengyuan Yang, Zhe Gan, Jianfeng Wang, Xiaowei Hu, Faisal Ahmed, Zicheng Liu,
  Yumao Lu, and Lijuan Wang.
\newblock {UniTAB}: Unifying text and box outputs for grounded vision-language
  modeling.
\newblock In \emph{Computer Vision -- ECCV 2022: 17th European Conference on
  Computer Vision, Proceedings, Part XXXVI}, pages 521--539, Tel Aviv, Israel,
  October 2022. Springer Nature Switzerland.

\bibitem[Yu et~al.(2016)Yu, Poirson, Yang, Berg, and Berg]{yu2016refcoco}
Licheng Yu, Patrick Poirson, Shan Yang, Alexander~C. Berg, and Tamara~L. Berg.
\newblock Modeling context in referring expressions.
\newblock In \emph{Computer Vision -- ECCV 2016: 14th European Conference on
  Computer Vision, Proceedings, Part II}, pages 69--85, Amsterdam, The
  Netherlands, October 2016. Springer International Publishing.

\bibitem[Zhang et~al.(2025)Zhang, Khayatkhoei, Chhikara, and
  Ilievski]{knowwhere2025}
Jiarui Zhang, Mahyar Khayatkhoei, Prateek Chhikara, and Filip Ilievski.
\newblock {MLLMs} know where to look: Training-free perception of small visual
  details with multimodal {LLMs}.
\newblock In \emph{Proceedings of the Thirteenth International Conference on
  Learning Representations}, pages 28669--28688, Singapore, April 2025. Curran
  Associates, Inc.

\bibitem[Zhu et~al.(2025)Zhu, Dai, and Sui]{zhu2025numbers}
Fangwei Zhu, Damai Dai, and Zhifang Sui.
\newblock Language models encode the value of numbers linearly.
\newblock In \emph{Proceedings of the 31st International Conference on
  Computational Linguistics}, pages 1645--1665, Abu Dhabi, United Arab
  Emirates, January 2025. Association for Computational Linguistics.

\bibitem[Zhu et~al.(2026)Zhu, Lu, Dong, Jiao, Wu, Du, Mao, Zhang, and
  Xue]{hitoken2026}
Xiuyuan Zhu, Ke Lu, Kun Dong, Siwen Jiao, Hao Wu, Zijin Du, Shun Mao, Dongming
  Zhang, and Jian Xue.
\newblock Hi-token: Hierarchical coordinate tokenization for generative visual
  grounding.
\newblock \emph{arXiv preprint arXiv:2608.03471}, 2026.

\end{thebibliography}
\end{document}